%% file: main.tex
\documentclass{article}
\usepackage[utf8]{inputenc}
\usepackage[T1]{fontenc}
\usepackage{microtype}
\usepackage{graphicx}
\usepackage{booktabs}
\usepackage{multirow}
\usepackage{array}
\usepackage{amsmath,amssymb}
\usepackage{xcolor}
\usepackage{hyperref}
\usepackage[preprint]{icml2027}

\hypersetup{
  allcolors=black,
  pdftitle={LoopDelta: Internal Bit Allocation for Cross-Loop Residual KV Codecs},
  pdfauthor={Yihan Xia, Deen Ma, Yuekun Tang, Zibin Lin, Shengli Zhang, Qing Yang, Taotao Wang},
  pdfsubject={Preprint}
}

\icmltitlerunning{LoopDelta: Internal Bit Allocation for Cross-Loop Residual KV Codecs}



\newcommand{\KL}{\mathrm{KL}}
\newcommand{\bitel}{\,\mathrm{bits/el}}

\newcommand{\Zhat}{\widehat{Z}}

\begin{document}

\twocolumn[
\icmltitle{LoopDelta: Internal Bit Allocation for\texorpdfstring{\\}{ }Cross-Loop Residual KV Codecs}
\icmlsetsymbol{equal}{\textdagger}
\icmlsetsymbol{corresponding}{*}
\begin{icmlauthorlist}
\icmlauthor{Yihan Xia}{szu,equal}
\icmlauthor{Deen Ma}{szu,equal}
\icmlauthor{Yuekun Tang}{szu}
\icmlauthor{Zibin Lin}{szu}
\icmlauthor{Shengli Zhang}{szu}
\icmlauthor{Qing Yang}{szu}
\icmlauthor{Taotao Wang}{szu,corresponding}
\end{icmlauthorlist}
\icmlaffiliation{szu}{College of Electronics and Information Engineering, Shenzhen University, Shenzhen, China}
\icmlcorrespondingauthor{Taotao Wang\textsuperscript{*}}{ttwang@szu.edu.cn}
\icmlkeywords{looped transformers, KV cache compression, residual quantization, bit allocation}
\vskip 0.25in
\input{sections/00_abstract}
]
\printAffiliationsAndNotice{\textsuperscript{\textdagger}These authors contributed equally to this work.\\}

\input{sections/01_intro}
\input{sections/02_background}
\input{sections/03_method}
\input{sections/04_eval}
\input{sections/05_related}
\input{sections/06_conclusion}

\section*{Impact Statement}
Compressing the key--value cache can reduce memory traffic during inference. The allocation also affects which tokens a model predicts, even when aggregate accuracy changes little. Before deployment, practitioners should evaluate the selected format on their intended tasks and measure its memory use under the intended serving workload.

\bibliographystyle{icml2027}
\bibliography{references}

\clearpage
\appendix
\input{sections/07_appendix}

\end{document}

%% file: sections/00_abstract.tex
\begin{abstract}
Looped transformers reuse the same layers but cache separate keys and values for each loop.
One way to compress these caches is to store a shared reference, or anchor, and encode each remaining loop as a residual relative to that anchor.
At fixed storage, lowering anchor precision frees bits for a residual but changes the residuals of every loop that uses the anchor.
We introduce LoopDelta to choose where to spend these bits without rerunning the model for every candidate.
We perturb each loop to measure how sensitive the output distribution is to cache errors, then weight each candidate's relative reconstruction error by that sensitivity.
Across two Ouro models and five budgets each, LoopDelta matches all ten choices made by exhaustive evaluation on calibration text.
Seven choices also minimize Kullback--Leibler (KL) divergence from the uncompressed model on held-out text among the candidates tested.
On Ouro-1.4B, transferring one bit of precision from the anchor to the first loop reduces KL by a third, whereas either other transfer increases it.
These results support using calibration to select for output fidelity and checking reasoning accuracy separately, as equal-storage KL gains do not consistently improve accuracy.
\end{abstract}

%% file: sections/01_intro.tex
\section{Introduction}
\label{sec:intro}

A looped transformer can increase its effective depth by applying the same layers repeatedly to each token. Ouro models run 24 or 48 layers four times~\citep{ouro2025}, and Huginn-3.5B runs four recurrent layers 32 times~\citep{huginn2025}. Each pass produces distinct keys and values (KV) that future tokens attend to at the corresponding loop. The KV cache therefore grows linearly with the number of loops even though the weights are shared.

One way to limit this growth is to quantize each loop's cache separately~\citep{welm2026,loopkv2026}. ResidualQuant~\citep{residualquant2026} exploits a further opportunity. Because loops often produce similar states, it stores one loop as a shared \emph{anchor} and encodes the difference between each remaining state and a scaled prediction from the anchor. In its four-loop configuration, the anchor receives four bits per element and each of the three residuals receives two.

Could one of those four anchor bits be more useful elsewhere? On Ouro-1.4B, we reduce the anchor to three bits and give the saved bit to one residual at a time, holding storage and group size fixed. Giving it to the first loop reduces the Kullback--Leibler (KL) divergence from the uncompressed model by 33.3\%. Giving it to the second or third increases divergence by 15.0\% or 19.3\%, respectively. Even the favorable transfer on Ouro-1.4B hurts fidelity on Ouro-2.6B in our initial implementation.

Two effects govern this choice. A loop may be sensitive to perturbations yet need few bits if the anchor already predicts it well. Conversely, reducing anchor precision changes the prediction used to form \emph{every} dependent residual. Measuring output KL directly captures both effects, but requires a model run for each combination of anchor, bitwidths and quantization group size.

\begin{figure*}[t]
\centering
\includegraphics[width=0.73\textwidth]{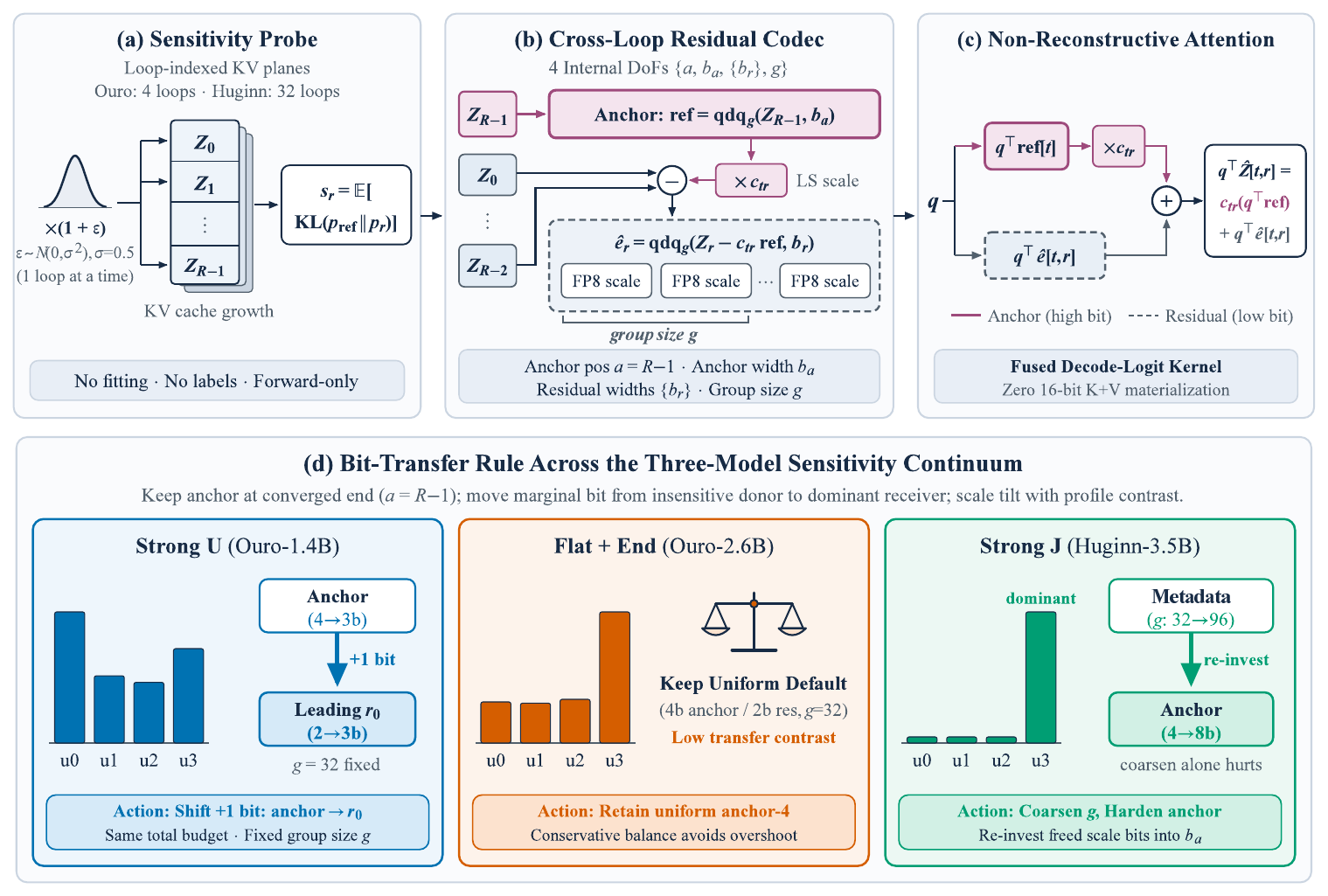}
\caption{\textbf{Overview of LoopDelta.} \textbf{(a)}~Forward-only multiplicative probe ($\sigma{=}0.5$, one loop at a time on calibration text) yields sensitivity $s_r$. \textbf{(b)}~Residual codec exposes anchor precision $b_a$, residual bitwidths $\{b_r\}$, and group size $g$ around anchor $\mathrm{ref}$ and residuals $\hat{e}_r$. \textbf{(c)}~Fused non-reconstructive kernel executes Eq.~\eqref{eq:algebra} without 16-bit KV buffers. \textbf{(d)}~Across the sensitivity continuum, allocation follows profile shape: anchor$\to r_0$ (U), uniform anchor-4 (flat), or metadata$\to$anchor (J, single-anchor).}
\label{fig:overview}
\end{figure*}

We introduce \textbf{LoopDelta}, a training-free method for selecting a residual codec configuration under a storage budget. We measure output sensitivity once per loop on calibration text. We then reuse the cached states to measure how much error each candidate leaves in each loop, fitting its residuals to its own quantized anchor. Weighting these errors by sensitivity gives a proxy for output KL. Figure~\ref{fig:overview} illustrates how we obtain the weights, allocate precision and execute supported formats.

We evaluate LoopDelta by separating three questions that arise when choosing a cache format.
\begin{itemize}\setlength{\itemsep}{0.5pt}\setlength{\parskip}{0pt}
\item \textbf{Can we avoid exhaustive model runs?} We derive a sensitivity-weighted score and a criterion for moving one bit between loops. Across five budgets on each of two Ouro models, the score selects the same configurations as exhaustive calibration. Seven of the ten also minimize held-out KL in their candidate pools.
\item \textbf{When does allocation improve fidelity?} Against calibrated uniform residuals, our choices lower held-out KL in five Ouro pools, tie in four and increase it by 0.48\% in one. On Huginn-3.5B, per-group allocation lowers KL by 15.55\% within ResidualQuant's eight-anchor partition at the same storage cost.
\item \textbf{How do mixed widths affect execution?} We extend fused attention to packed three-bit residuals and coarse quantization groups. In a 32K attention microbenchmark on Ouro-1.4B, the first-loop transfer takes 1.567\,ms versus 1.755\,ms for fused uniform residuals at equal storage.
\end{itemize}

%% file: sections/02_background.tex
\section{Background and Problem Formulation}
\label{sec:background}

\paragraph{Looped language models and KV cache.} A looped transformer applies one block $R$ times per token. We evaluate three public models: \textbf{Ouro-1.4B} ($24$ layers $\times 4$ loops, $16$ KV heads, $d{=}128$, $96$ slots), \textbf{Ouro-2.6B} ($48{\times}4$), and \textbf{Huginn-3.5B} ($4$ recurrent layers $\times 32$ loops plus prelude/coda, $55$ heads, $d{=}96$, $128$ recurrent slots). Each slot stores post-RoPE K and V per loop:
\begin{equation}
Z_{l,h}\in\mathbb{R}^{T\times R\times d},\qquad Z_{l,h}[t,r,:]=\text{K or V of loop }r\text{ at }t,\label{eq:cache}
\end{equation}
where $l,h,t$ index layer, head and token, $T$ is the cached length and $d$ is the head dimension. We compress K and V separately. Each loop attends to its own cache, so the number of cached elements grows linearly with $R$.

\paragraph{Cross-loop residual quantization.} \label{sec:rq} ResidualQuant~\citep{residualquant2026} partitions the $R$ loops into $|\mathcal{A}|{=}R/M$ subblocks of length $M$, designates each subblock's converged end loop $a{\in}\mathcal{A}$ as a higher-precision \emph{anchor} ($b_a$ bits), and reconstructs every non-anchor loop $r{\notin}\mathcal{A}$ in that subblock from its anchor:
{\allowdisplaybreaks
\begin{align}
\Zhat[:,a] &= \mathrm{qdq}_{g}(Z[:,a],\,b_a), \quad \mathrm{ref}=\Zhat[:,a],\label{eq:anchor}\\
c_{tr} &= \frac{\langle Z[t,r],\,\mathrm{ref}[t]\rangle}{\max(\lVert\mathrm{ref}[t]\rVert_2^{2},\,\varepsilon)},\label{eq:scale}\\
\Zhat[:,r] &= c_{r}\,\mathrm{ref} + \mathrm{qdq}_{g}\!\left(Z[:,r]-c_{r}\mathrm{ref},\,b_r\right),\label{eq:residual}
\end{align}}%
where $\mathrm{qdq}_g$ is group-wise affine quantize--dequantize with group size $g$ and \texttt{fp8-e4m3} scale/offset, $\varepsilon{=}10^{-12}$ guards zero-norm anchors, and $c_{tr}$ is a 16-bit per-token least-squares scalar. ResidualQuant sets $b_a{=}4$, uniform $b_r{=}2$, and $g{=}32$, using $|\mathcal{A}|{=}1$ ($M{=}4$) on Ouro and $|\mathcal{A}|{=}8$ periodic anchors $8{\times}[2,2,2,4]$ ($M{=}4$, 9,600 bits/group) on Huginn-3.5B; we evaluate \emph{both} that official 8-anchor partition and single-global-anchor ($|\mathcal{A}|{=}1, M{=}32$, UnifRes-1A) Huginn codecs. We count stored bits per token for each $(l,h,\mathrm{K|V})$ group as
\begin{equation}
\mathrm{bits} = \sum_{a \in \mathcal{A}}\!\bigl(d\,b_a + 16\lceil d/g_a\rceil\bigr) + \sum_{r\notin \mathcal{A}}\!\bigl(d\,b_r + 16\lceil d/g_r\rceil + 16\bigr),
\label{eq:bits}
\end{equation}
counting anchor payload and 16-bit (\texttt{fp8} scale+offset) group metadata, plus residual payload, metadata, and the 16-bit $c_{tr}$ scalar ($g$ divides $d$ exactly across the listed residual $(d,g)$ pairs: $g{\in}\{32,64\}$ for $d{=}128$ and $g{\in}\{16,32,96\}$ for $d{=}96$). All equal-budget comparisons match Eq.~\eqref{eq:bits} exactly.

\paragraph{The internal allocation space.} \label{sec:space} Whereas dense allocators pick widths in $\{2,4,8,16\}$ per cell~\citep{welm2026,loopkv2026}, a residual codec exposes
\begin{equation}
\mathcal{D}=\bigl(\mathcal{A},\; \{b_a\}_{a\in\mathcal{A}},\; \{b_r\}_{r\notin\mathcal{A}},\; \{g_r\}_{r=0}^{R-1}\bigr).
\label{eq:space}
\end{equation}
Our templates fix $\mathcal{A}$ at each partition's terminal loop, while our Ouro grid search (\S\ref{sec:eval-oracle}) also searches $a{\in}\{0,3\}$. Increasing anchor precision changes the prediction for all dependent residuals. Coarsening $g$ frees $16(\lceil d/g_{\mathrm{old}}\rceil{-}\lceil d/g_{\mathrm{new}}\rceil)$ metadata bits/loop but makes more elements share a scale and offset. Table~\ref{tab:notation} summarizes the quantities used to score a configuration.

\begin{table}[t]
\centering\small
\caption{Quantities used in allocation. Each candidate includes the metadata needed to decode it.}
\label{tab:notation}
\begin{tabular}{@{}ll@{}}
\toprule
Symbol & Meaning \\
\midrule
$R,M$ & Loops in the model and per anchor block \\
$\mathcal A,a,r$ & Anchor set, anchor index and loop index \\
$b_a,b_r,g_r$ & Anchor bits, residual bits and group size \\
$Z_r,\widehat Z_r$ & Original and reconstructed states \\
$s_r,E_r$ & Output sensitivity and mean KV energy \\
$D_r,\tilde D_r$ & Squared error and error relative to energy \\
$B,\mathcal C_B$ & Storage budget and candidate pool \\
\bottomrule
\end{tabular}
\end{table}

%% file: sections/03_method.tex
\section{Method: Allocating Bits Inside the Residual Codec}
\label{sec:method}

\subsection{The loop-sensitivity profile}
\label{sec:method-probe}

\begin{figure}[t]
\centering
\includegraphics[width=0.92\columnwidth]{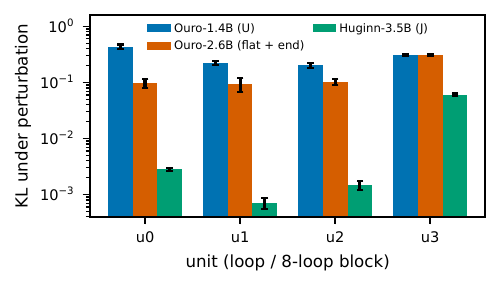}
\caption{Calibration loop-sensitivity profiles (\S\ref{sec:method-probe}). Ouro units are loops; Huginn units are 8-loop blocks.}
\label{fig:profiles}
\end{figure}

Our starting point is to measure how strongly KV perturbations at each loop affect the model's output distribution, providing a task-agnostic signal for budget allocation. We inject multiplicative Gaussian noise ($\sigma{=}0.5$) into one loop at a time (all layers, heads, K and V), rerun the prefix, and measure closed-loop KL against the exact pass:
\begin{equation}
s_r=\mathbb{E}_{x}\bigl[\KL\bigl(p_{\mathrm{ref}}\,\Vert\,p_{r}\bigr)\bigr],\qquad r=0,\dots,R{-}1.
\label{eq:sensitivity}
\end{equation}
On Ouro we run four passes per sequence over eight WikiText-2 \emph{train} blocks ($\sim$1\,min GPU time, no labels or test data); on 32-loop Huginn we profile four 8-loop blocks for diagnostic shape and construct per-loop proxy weights on calibration sequences 0--2 by rescaling per-loop perturbation KL within each 8-loop block to its block-level calibration mean. Figure~\ref{fig:profiles} shows individual loops for Ouro and blocks for Huginn.

\subsection{Second-order energy-normalized distortion model}
\label{sec:method-law}

Let $E_r = \mathbb{E}[\|Z_r\|_2^2]$ be loop $r$'s mean squared KV energy and $\delta = \hat{Z}-Z$ the quantization error. Let $H_x$ denote the Hessian of output KL with respect to the cache for input $x$. Expanding $\KL(p_{\mathrm{ref}}\Vert p_{\hat{Z}})$ to second order around exact states gives
\begin{equation}
\mathbb{E}[\Delta\KL] \approx \frac{1}{2}\mathbb{E}_{x}\!\bigl[\operatorname{tr}(H_x C_x)\bigr]
\approx \sum_{r=0}^{R-1} \frac{1}{2}\bar{h}_r D_r(b_r),
\label{eq:firstorder}
\end{equation}
where $C_x=\mathbb{E}[\delta\delta^\top \mid x]$ and $D_r(b_r)=\mathbb{E}[\|\hat{Z}_r - Z_r\|_2^2]$. The second approximation neglects cross-loop Hessian coupling and replaces within-loop curvature by an effective scalar $\bar{h}_r$. Multiplicative perturbations depend jointly on local curvature and KV energy ($s_r \approx \frac{\sigma^2}{2}\bar{h}_r E_r$), and quantization distortion scales with the same KV energy; normalizing distortion by $E_r$ avoids double-counting energy. Defining dimensionless distortion $\tilde{D}_r(b_r,g) = D_r(b_r,g)/E_r \approx \tilde{A}_r 2^{-2b_r}$ and assuming multiplicative noise and quantization error share approximately the same effective curvature $\bar{h}_r$, substituting $\bar{h}_r = 2s_r/(\sigma^2 E_r)$ cancels $E_r$ in the distortion proxy:
\begin{equation}
\frac{1}{2}\bar{h}_r D_r = \frac{s_r}{\sigma^2}\,\tilde{D}_r(b_r,g) \approx \frac{s_r}{\sigma^2}\,\tilde{A}_r 2^{-2b_r}.
\label{eq:energy_cancel}
\end{equation}
The anchor affects $\tilde A_r$ through the energy left after prediction. For nonzero $z{=}Z[t,r]$ and $v{=}\mathrm{ref}[t]$ with $\rho_{tr}{=}\langle z,v\rangle/(\|z\|_2\|v\|_2)$ and the exact least-squares $c_{tr}$ before $\varepsilon$-flooring and 16-bit rounding, projection yields $\|z{-}c_{tr}v\|_2^2{=}\|z\|_2^2(1{-}\rho_{tr}^2)$ (zero vectors are excluded from $\rho_{tr}$), giving energy-weighted $\rho_r^2{=}\mathbb{E}[\|z\|_2^2\rho_{tr}^2]/\mathbb{E}[\|z\|_2^2]$ and $\tilde{A}_r \approx \kappa_r(g)(1{-}\rho_r^2)$ (taking $\kappa_r(g){\approx}1$ across fixed-$g$ comparisons). Because $e_r{=}Z_r{-}c_r\mathrm{ref}$ fits the quantized anchor, $\hat{Z}_r{-}Z_r{=}\mathrm{qdq}_g(e_r,b_r){-}e_r$. Thus anchor quantization modulates residual energy/distribution instead of adding an independent error term. For the anchor itself, we approximate its normalized distortion as $\tilde{D}_a \approx \eta_a 2^{-2b_a}$, taking $\eta_a{\approx}1$ in the analytical templates below.

\paragraph{Which terms help predict single-loop KL?}
We quantize one loop at a time at 2, 3 or 4 bits with $g{=}32$, keeping the anchor exact when testing a residual. We average each intervention over eight calibration blocks and compare four scores on the same 12 loop--precision pairs per model (Table~\ref{tab:terms}). With $\sigma{=}0.5$, sensitivity weighting improves the rank correlation of normalized distortion on both models. On Ouro-2.6B, raw distortion alone ranks the interventions slightly better than the full score. These correlations describe individual errors on calibration text. We evaluate complete schedules on held-out text in Table~\ref{tab:oracle}.

\begin{table}[t]
\centering\small
\caption{Correlation with single-loop KL. Each column uses the same interventions across scores. We normalize squared error within each layer and KV type before averaging.}
\label{tab:terms}
{\begin{tabular*}{\columnwidth}{@{\extracolsep{\fill}}lrrrr@{}}
\toprule
& \multicolumn{2}{c}{Ouro-1.4B} & \multicolumn{2}{c}{Ouro-2.6B}\\
Score & $r$ & $\rho$ & $r$ & $\rho$\\
\midrule
$D_r$ & .9782 & .9580 & .9982 & .9650\\
$\tilde D_r$ & .9966 & .9720 & .9810 & .9510\\
$s_r D_r$ & .9898 & .9790 & .9958 & .9441\\
$s_r \tilde D_r$ & .9968 & .9860 & .9984 & .9580\\
\bottomrule
\end{tabular*}}
\end{table}

Across Huginn Block~3 ($r{=}24\dots 31$), $r{=}0.9973$ while $\rho{=}0.4557$: high $r$ reflects dominant anchor influence at $r{=}31$ ($16.9\times$ sensitivity), whereas the 21 non-anchor points drop to $r{=}0.292, \rho{=}0.187$ near the $\sim 10^{-3}$ KL floor; the proxy thus tracks dominant anchor sensitivity but ranks nearly converged loops weakly.

For equal-cost bit transfers with fixed distortion coefficients and all other codec parameters unchanged, shifting one bit from donor $j$ ($b_j\!\to\!b_j{-}1$) to receiver $u$ ($b_u\!\to\!b_u{+}1$) lowers the separable Eq.~\eqref{eq:energy_cancel} proxy if and only if
{\begin{equation}
\frac{s_u}{s_j}\cdot\frac{\tilde{A}_u}{\tilde{A}_j}\cdot 2^{-2(b_u - b_j)} > 4.
\label{eq:transfer}
\end{equation}}
From the uniform reference ($b_a{=}4, b_r{=}2$), $2^{-2(2-4)}{=}16$ specializes anchor$\to r_0$ transfer, and coarsening $g_{\mathrm{old}}\!\to\!g_{\mathrm{new}}$ across $R{-}|\mathcal{A}|$ residuals releases metadata bits $\Delta_{\mathrm{meta}}$:
\begin{equation}
\begin{aligned}
4\,\frac{s_{r_0}}{s_a}\,\frac{1-\rho_{r_0}^2}{\eta_a} &> 1, \\
\Delta_{\mathrm{meta}} &= 16(R{-}|\mathcal{A}|)\!\left(\left\lceil\tfrac{d}{g_{\mathrm{old}}}\right\rceil - \left\lceil\tfrac{d}{g_{\mathrm{new}}}\right\rceil\right).
\end{aligned}
\label{eq:regimes}
\end{equation}
With exact energy-weighted calibration $\rho_r^2{=}0.756,0.894,0.965$ on Ouro-1.4B (residual energy fractions $1{-}\rho_r^2{=}0.244,0.106,0.035$; Ouro-2.6B: $0.779,0.898,0.963$; $\eta_a{\approx}1$), we use Eq.~\eqref{eq:regimes} to distinguish the three analytical regimes: on Ouro-1.4B, loop~0 scores $4{\times}1.39{\times}0.244{=}1.36 > 1$ (favorable), while loops~1 and~2 score $0.30$ and $0.09 < 1$ (unfavorable); on Ouro-2.6B ($s_0/s_a{=}0.314$, $1{-}\rho_0^2{=}0.221$), loop~0 scores $0.28 < 1$; on single-anchor Huginn ($|\mathcal{A}|{=}1$, $41\times$ Block~3 vs.\ Block~2 contrast), coarsening $g{=}32\!\to\!96$ frees 992 residual-side metadata bits across 31 residuals (plus 32 anchor-side bits if $g_a$ also coarsens) to fund $b_a{=}4\!\to\!8$ (384 bits, staying well below the 8,368b ceiling), whereas on 8-anchor Huginn ($|\mathcal{A}|{=}8$) 24 residuals free only 768 bits against 3,072 needed for eight anchors, motivating finer-grained per-group allocation instead.

\subsection{Templates, calibration-based selection, and fused decoding}
\label{sec:method-recipe}
\label{sec:method-algebra}

\paragraph{Profile-guided allocation templates.} Keeping terminal anchors ($a{=}R{-}1$ for $|\mathcal{A}|{=}1$), profile shape selects: \textbf{(1)~Strong U} (Eq.~\eqref{eq:regimes} $>1$): shift one bit anchor$\to r_0$ ($b_a{=}3, \{3,2,2\}, g{=}32$); \textbf{(2)~Flat}: keep uniform anchor-4 ($g{=}32$); \textbf{(3)~Strong J} ($|\mathcal{A}|{=}1$): coarsen $g{=}32\!\to\!96$ and reinvest freed scale bits into $b_a{=}4\!\to\!8$.

\paragraph{Selecting a configuration.} The transfer criterion holds the distortion coefficients fixed. In a search over complete configurations, however, changing the anchor changes the residuals, and a larger group can increase quantization error. We therefore measure each candidate's distortion directly on cached calibration states. For a budget $B$, let $\mathcal C_B$ be the finite pool of feasible configurations from Eq.~\eqref{eq:space}. We select
{\begin{equation}
\theta_B^\star=\arg\min_{\theta\in\mathcal C_B}
\sum_{r=0}^{R-1}\frac{s_r}{\sigma^2}\,\tilde D_r^{\mathrm{calib}}(\theta).
\label{eq:select}
\end{equation}}
For each candidate we quantize its anchors, refit the scales and form the residuals using Eqs.~\eqref{eq:anchor}--\eqref{eq:residual}. We measure relative squared error after reconstruction, so each term depends on the complete configuration. We reuse the sensitivity weights and original states across candidates. Scoring another configuration requires no additional model pass.

\paragraph{Fused decoding of heterogeneous codecs.} We retain ResidualQuant's non-reconstructive attention algebra~\citep[\S4.2]{residualquant2026}:
\begin{equation}
q^{\top}\Zhat[t,r]=c_{tr}\,\bigl(q^{\top}\mathrm{ref}[t]\bigr)+q^{\top}\hat e[t,r].
\label{eq:algebra}
\end{equation}
The reference vLLM kernels support uniform $\{2,4\}$-bit caches at $g{=}32$. We extend Eq.~\eqref{eq:algebra} to a fused Split-$K$ Triton Flash-Decoding kernel with packed $\{2,3,4,8\}$-bit residuals, \texttt{fp8} scales/offsets, online softmax, and in-register V aggregation without 16-bit KV reconstruction buffers.

\begin{figure*}[t]
\centering
\includegraphics[width=0.76\textwidth]{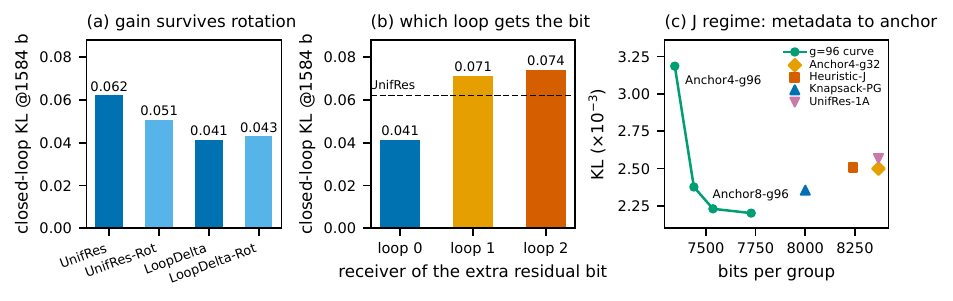}
\caption{Allocation behavior across three operating regimes. (a)~Rotation ablation on Ouro-1.4B. (b)~Direction test: moving one bit to loop~0 (dominant) vs.\ loops~1/2; dashed line is UnifRes. (c)~On five Huginn blocks with a single anchor, spending the metadata savings on anchor bits lowers KL monotonically at $g{=}96$.}
\label{fig:regime}
\end{figure*}

%% file: sections/04_eval.tex
\section{Evaluation}
\label{sec:eval}

\subsection{Experimental setup and low-rank comparison}
\label{sec:eval-setup}
\label{sec:eval-c1}

We calibrate Ouro codecs on 32 WikiText-2~\citep{wikitext2} train blocks and evaluate KL after rerunning the model with the compressed cache (closed-loop KL) on 16 disjoint test blocks; Huginn calibrates weights on sequences 0--2 and evaluates on a 5-sequence diagnostic subset (3--7) and a 32-sequence disjoint held-out suite (3--34). For allocation and full-KV comparisons we reconstruct from stored metadata alone. PyTorch and Triton agree exactly at BF16 precision on the serialized Ouro-1.4B and Huginn caches, as detailed in Appendix~\ref{app:codec}. Downstream generation uses stop-string truncation on Ouro-1.4B across full GSM8K ($n{=}1319$, 3-shot)~\citep{gsm8k2021} and full MATH-500 ($n{=}500$)~\citep{math500} under full-KV (prompt + causal per-token decode) compression, plus Ouro-2.6B full GSM8K ($n{=}1319$, full-KV) and 3-seed sampling (Appendix~\ref{app:sampling}). Sensitivity probes use eight train blocks disjoint from all evaluation data. Intervals are 95\% paired $t$-intervals over sequences, and downstream accuracy tests use unadjusted exact two-sided McNemar $p$-values unless stated otherwise.

For context, we also compare residual and low-rank coding at equal payload in Appendix~\ref{app:family-rotation}. We use the initial implementation for that comparison and the bitstream-exact codec for selecting configurations.

\subsection{Allocation across model dynamics}
\label{sec:eval-c2}

\paragraph{Profiles and Strong U (Ouro-1.4B).} \label{sec:eval-profiles} \label{sec:eval-u} Figure~\ref{fig:profiles} shows the calibration profiles, whose shapes recur on held-out blocks as reported in Appendix~\ref{app:profiles}. We observe a strong U on Ouro-1.4B ($[0.435,0.223,0.201,0.313]$), flat early loops with an elevated end on Ouro-2.6B ($[0.097,0.094,0.103,0.309]$), and strong J on Huginn-3.5B ($[0.0028,0.0007,0.0015,0.060]$, $41\times$ Block~3 vs.\ Block~2). On Ouro-1.4B at fixed 1,584 bits ($g{=}32$), shifting one anchor bit to loop~0 (LoopDelta: $b_a{=}3, \{3,2,2\}$) reduces KL from UnifRes's 0.0621 to 0.0414 ($-33.3\%$, 13/16 seqs, $[-0.0328,-0.0086]$). We isolate the effect of the recipient in Figure~\ref{fig:regime}b. Giving that bit to loop~1 or~2 degrades KL to 0.0714 ($+15.0\%$) and 0.0741 ($+19.3\%$), matching the sensitivity ordering ($0.435 > 0.223 > 0.201$). As Figure~\ref{fig:regime}a shows, with Hadamard rotation, LoopDelta-Rot lowers UnifRes-Rot from 0.0509 to 0.0430 ($-15.5\%$, 12/16, $[-0.0150,-0.0007]$), and unrotated LoopDelta beats rotated UnifRes-Rot ($-18.6\%$).

\paragraph{Ouro-2.6B.} \label{sec:eval-flat} Both manual transfers increase KL in the initial implementation, as shown in Table~\ref{tab:ouro26}. With the bitstream-exact quantizer, UnifRes achieves the lowest held-out KL (0.01629) among 34 configurations at 1,584 bits. Our selection from Eq.~\eqref{eq:select} ranks second at 0.01637, a difference of 0.48\%.

\paragraph{Single-anchor Huginn (min--max quantizer).} \label{sec:eval-j} A single-loop probe across Huginn Block~3 ($r{=}24\dots 31$, calib seqs 0--2) shows a steep rise $[1.90,2.38,2.97,3.61,6.57,9.04,16.47,32.21]{\times}10^{-3}$: loop~31 alone carries $16.9\times$ the sensitivity of $r{=}24$ ($42.9\%$ of Block~3). This concentration motivates spending more bits on the final anchor. Appendix~\ref{app:knapsack} gives the initial single-anchor results and explains why the quantizer matters.

\begin{table*}[t]
\centering\footnotesize\setlength{\tabcolsep}{3.0pt}\renewcommand{\arraystretch}{1.02}
\caption{Huginn-3.5B unified \texttt{fp8}-affine evaluation against ResidualQuant v2's official multi-anchor recipe ($|\mathcal{A}|{=}8, M{=}4$: $8{\times}[2,2,2,4]$, 9,600 bits) across $n{=}32$ held-out sequences (3--34; KL $\times 10^{-3}$). Paired $\Delta$ and continuity-corrected two-sided Wilcoxon $p$ are relative to official RQ-8A-g32.}
\label{tab:huginn_ma}
\begin{tabular}{@{}lccccccc@{}}
\toprule
Variant & Partition / Config & Bits & Mean $\pm$ SD & Median (IQR) & $\Delta$ vs.\ RQ & Wins & Wilcoxon $p$ \\
\midrule
RQ-8A-g16 & $8{\times}[2,2,2,4]$, $g{=}16$ & 11,136 & $2.66 \pm 1.36$ & 2.32 (1.01) & $-17.35\%$ & 28/32 & $0.0002$ \\
RQ-8A-g32 (official RQ) & $8{\times}[2,2,2,4]$, $g{=}32$ & 9,600 & $3.22 \pm 1.73$ & 2.70 (1.67) & ref. & \textendash & \textendash \\
\textbf{Knap-8A-9600 (LoopDelta)} & Per-group knapsack atop 8A & \textbf{9,600} & $\mathbf{2.72 \pm 1.65}$ & \textbf{2.13 (1.58)} & $\mathbf{-15.55\%}$ & \textbf{29/32} & $\mathbf{2.69{\times}10^{-5}}$ \\
LD-8A-Static-9504 & Block-uniform 8A tilt & 9,504 & $3.86 \pm 2.54$ & 3.21 (1.88) & $+20.01\%$ & 12/32 & $0.3263$ \\
RQ-4A-g32 & $4{\times}$[8-loop, A4R2], $g{=}32$ & 8,896 & $3.30 \pm 1.80$ & 2.66 (1.73) & $+2.36\%$ & 19/32 & $0.8152$ \\
RQ-2A-g32 & $2{\times}$[16-loop, A4R2], $g{=}32$ & 8,544 & $3.31 \pm 1.95$ & 2.44 (1.39) & $+2.92\%$ & 23/32 & $0.0530$ \\
UnifRes-1A-g32 & $1{\times}$[32-loop, A4R2], $g{=}32$ & 8,368 & $3.34 \pm 1.98$ & 2.65 (1.37) & $+3.73\%$ & 19/32 & $0.3082$ \\
LD-4A-Static-8224 & Heterogeneous 4A static & 8,224 & $3.36 \pm 1.85$ & 2.54 (2.29) & $+4.27\%$ & 23/32 & $0.2207$ \\
\textbf{LD-1A-Anchor8-g96} & $1{\times}$[32-loop, A8R2], $g{=}96$ & \textbf{7,728} & $\mathbf{3.10 \pm 1.85}$ & \textbf{2.61 (1.80)} & $\mathbf{-3.71\%}$ & \textbf{23/32} & $\mathbf{0.0280}$ \\
\bottomrule
\end{tabular}
\end{table*}

\begin{table*}[t]
\centering\footnotesize\setlength{\tabcolsep}{1.6pt}\renewcommand{\arraystretch}{1.00}
\caption{Held-out regret within finite candidate pools $\mathcal{C}_B$: 113 enumerated configs per Ouro model (16 held-out blocks) and four cumulative Huginn-3.5B pools ($n{=}32$; KL $\times 10^{-3}$). Ouro schedules list $(a,\,b_a,\,\{b_r\},\,g)$. Uniform column reports \emph{Default Uniform} / \emph{Calib-Uniform} (terminal anchor, uniform $\{2,2,2\}$ residuals, selecting $(b_a,g)$ by calibration KL) to separate $(b_a,g)$ choice from non-uniform residual allocation.}
\label{tab:oracle}
\begin{tabular}{@{}lccccccc@{}}
\toprule
Model & Budget ($|\mathcal{C}_B|$) & Pool Oracle $\theta_B^{\mathrm{test}}$ & Oracle KL & Proxy choice (Rank) & Pick KL & LD Regret & Unif-Def / Calib-Unif \\
\midrule
Ouro-1.4B & 1,200 (2)  & $(3,\,2,\,\{2,2,2\},\,64)$ & 0.26738 & $(3,\,2,\,\{2,2,2\},\,64)$ (1/2)  & 0.26738 & \textbf{+0.00\%} & +0.00\% / +0.00\% \\
Ouro-1.4B & 1,328 (9)  & $(3,\,3,\,\{2,2,2\},\,64)$ & 0.11843 & $(3,\,3,\,\{2,2,2\},\,64)$ (1/9)  & 0.11843 & \textbf{+0.00\%} & +39.27\% / +0.00\% \\
Ouro-1.4B & 1,456 (20) & $(3,\,3,\,\{3,2,2\},\,64)$ & 0.06176 & $(3,\,3,\,\{3,2,2\},\,64)$ (1/20) & 0.06176 & \textbf{+0.00\%} & +23.66\% / +23.66\% \\
Ouro-1.4B & 1,584 (34) & $(3,\,4,\,\{3,2,2\},\,64)$ & 0.03775 & $(3,\,4,\,\{3,2,2\},\,64)$ (1/34) & 0.03775 & \textbf{+0.00\%} & +64.53\% / +64.53\% \\
Ouro-1.4B & 1,712 (48) & $(3,\,4,\,\{4,2,2\},\,64)$ & 0.02530 & $(3,\,4,\,\{3,2,2\},\,32)$ (2/48) & 0.02711 & +7.17\% & +133.88\% / +133.88\% \\
\midrule
Ouro-2.6B & 1,200 (2)  & $(0,\,2,\,\{2,2,2\},\,64)$ & 0.11787 & $(0,\,2,\,\{2,2,2\},\,64)$ (1/2)  & 0.11787 & \textbf{+0.00\%} & +25.41\% / +25.41\% \\
Ouro-2.6B & 1,328 (9)  & $(3,\,3,\,\{2,2,2\},\,64)$ & 0.03806 & $(3,\,3,\,\{2,2,2\},\,64)$ (1/9)  & 0.03806 & \textbf{+0.00\%} & +143.46\% / +0.00\% \\
Ouro-2.6B & 1,456 (20) & $(3,\,4,\,\{2,2,2\},\,64)$ & 0.02401 & $(3,\,4,\,\{2,2,2\},\,64)$ (1/20) & 0.02401 & \textbf{+0.00\%} & +14.34\% / +0.00\% \\
Ouro-2.6B & 1,584 (34) & $(3,\,4,\,\{2,2,2\},\,32)$ & 0.01629 & $(3,\,4,\,\{3,2,2\},\,64)$ (2/34) & 0.01637 & +0.48\% & +0.00\% / +0.00\% \\
Ouro-2.6B & 1,712 (48) & $(3,\,4,\,\{3,3,2\},\,64)$ & 0.01077 & $(3,\,5,\,\{3,2,2\},\,64)$ (3/48) & 0.01275 & +18.46\% & +38.07\% / +38.07\% \\
\midrule
Huginn-3.5B & $\le$7,728 (2)  & LD-1A-A8-g96     & 3.100 & LD-1A-A8-g96 (1/2)     & 3.100 & \textbf{+0.00\%} & +35.42\% (Coarsen) \\
Huginn-3.5B & $\le$8,368 (6)  & LD-1A-A8-g96     & 3.100 & UnifRes-1A-g32 (2/6)   & 3.339 & +7.72\% & +7.72\% (Unif-1A) \\
Huginn-3.5B & $\le$8,896 (8)  & LD-1A-A8-g96     & 3.100 & RQ-4A-g32 (2/8)        & 3.295 & +6.30\% & +7.72\% (Unif-1A) \\
Huginn-3.5B & $\le$9,600 (11) & Knap-8A-9600     & 2.719 & Knap-8A-9600 (1/11)    & 2.719 & \textbf{+0.00\%} & +18.41\% (RQ-8A) \\
\bottomrule
\end{tabular}
\end{table*}

\paragraph{Huginn with multiple anchors.} We vary the number of anchors under the same bitstream-exact quantizer. Table~\ref{tab:huginn_ma} reports results on 32 held-out sequences. At the original eight anchors and 9,600 bits, per-group knapsack allocation lowers mean KL by 15.55\% relative to ResidualQuant, from $3.22$ to $2.72$ in units of $10^{-3}$ (29/32 wins, $p{=}2.69{\times}10^{-5}$). A static eight-anchor allocation at 9,504 bits increases KL by 20.01\%. With one anchor, Anchor8-g96 uses 19.5\% fewer bits than the eight-anchor reference and lowers observed KL by 3.71\% ($p{=}0.0280$). Relative to UnifRes-1A, it saves 7.6\% and reduces KL by 7.17\% (26/32 wins, $p{=}0.0081$).

\subsection{Calibration-based selection and oracle regret}
\label{sec:eval-oracle}

We distinguish two sources of error. Scoring candidates with Eq.~\eqref{eq:select} can change which configuration wins on calibration text. Even exhaustive calibration can select a configuration that loses on held-out text. For each pool we define the held-out oracle $\theta_B^{\mathrm{test}}$ and the relative excess KL (regret) as
{\begin{equation}
\begin{aligned}
\theta_B^{\mathrm{test}}&=\arg\min_{\theta\in\mathcal C_B}\KL_{\mathrm{test}}(\theta),\\
\mathrm{Regret}(\theta)&=\frac{\KL_{\mathrm{test}}(\theta)}
{\KL_{\mathrm{test}}(\theta_B^{\mathrm{test}})}-1.
\end{aligned}
\label{eq:regret}
\end{equation}}
We use this oracle only for evaluation. Table~\ref{tab:oracle} reports the selected configurations and their held-out ranks. On Ouro, $\mathcal{C}_B$ enumerates exact-budget slices totaling 113 configs/model ($a{\in}\{0,3\}$, $b_a{\in}\{2..6\}$, all 27 residual triples for $a{=}3$ plus uniform/tilts for $a{=}0$, $g{\in}\{32,64\}$, $B{\in}\{1200..1712\}$; 8 calib / 16 test blocks). On Huginn, $\mathcal{C}_B$ forms cumulative $\le B$ pools over 11 unified \texttt{fp8}-affine candidates (calibration sequences 0--2 and test sequences 3--34). Computing sensitivities and slot distortions takes 9.49\,s (1.4B) and 30.81\,s (2.6B), before summing the scores. Exhaustive closed-loop scoring on the same eight calibration blocks takes 68.77 and 159.75\,s, respectively.

\begin{figure*}[t]
\centering
\includegraphics[width=0.76\textwidth]{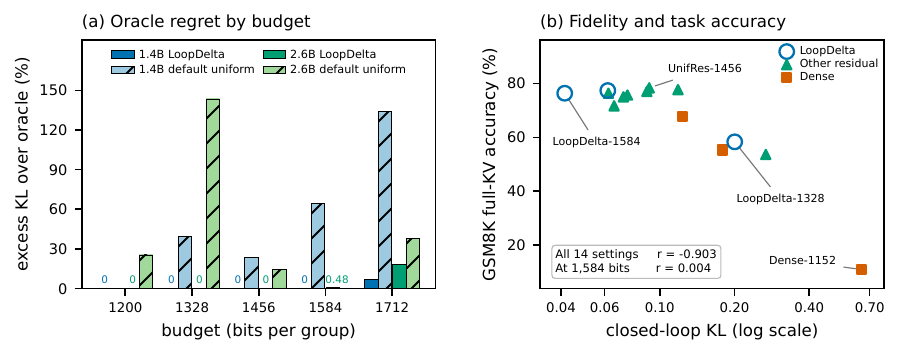}
\caption{(a)~Held-out KL regret against the best candidate at each budget (113 configurations per Ouro model). Hatched bars use the default uniform baseline in Table~\ref{tab:oracle}. (b)~Full-KV GSM8K accuracy and KL on Ouro-1.4B ($n{=}300$). Pearson $r$ uses $\log_{10}\KL$ across all 14 configurations or the six at 1,584 bits.}
\label{fig:oracle}
\end{figure*}

\paragraph{Which errors come from the proxy?} In each of the ten Ouro pools we select a schedule twice, first by the proxy and then by exhaustive calibration KL. Both procedures choose the same schedule every time. Figure~\ref{fig:oracle}a shows held-out regret. Seven choices also minimize held-out KL. The remaining three miss by $7.17\%$ on Ouro-1.4B (1,712b) and $0.48\%$ and $18.46\%$ on Ouro-2.6B (1,584b and 1,712b). Thus replacing the proxy with exhaustive scoring on the same text leaves all three misses unchanged. Against calibrated uniform residuals, the proxy lowers test KL in five pools, ties in four and increases KL by $0.48\%$ in one. On Huginn, our choice reaches Rank~1 ($0.00\%$ regret) at $\le$7,728b and $\le$9,600b and Rank~2 at $\le$8,368b ($+7.72\%$) and $\le$8,896b ($+6.30\%$); restricting $\le$9,600b to static-only arms yields Rank~2/9 ($+3.85\%$). On Ouro-1.4B the fixed loop-level transfer recovers 89\% of the KL reduction from per-group allocation (0.0414 vs.\ 0.0389, as detailed in Appendix~\ref{app:knapsack}).

\subsection{Codec structure, fidelity, and downstream accuracy}
\label{sec:eval-c3}

\begin{figure}[t]
\centering
\includegraphics[width=0.77\columnwidth]{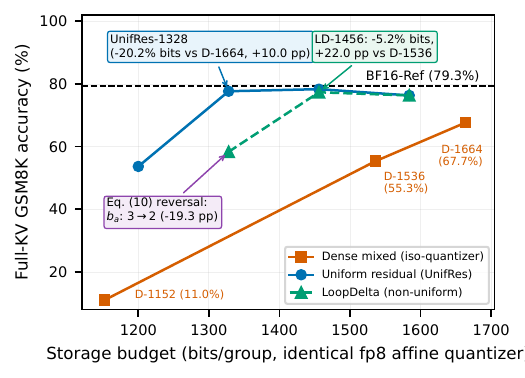}
\caption{Strict iso-quantizer quality--storage frontier on Ouro-1.4B full-KV GSM8K ($n{=}300$, bitstream-exact codec; Appendix Table~\ref{tab:pareto}). Residual coding outperforms dense baselines at lower tested budgets; the predicted penalty from Eq.~\eqref{eq:transfer} occurs at $b_a{=}3\!\to\!2$, matching the $-19.3$\,pp drop.}
\label{fig:pareto}
\end{figure}

\paragraph{Strict iso-quantizer residual vs.\ dense frontier.} To avoid budget or quantizer confounds, we evaluate ten Ouro-1.4B arms under the identical bitstream-exact \texttt{fp8}-affine quantizer ($n{=}300$ full-KV GSM8K). Figure~\ref{fig:pareto} shows the accuracy--storage trade-off, and Appendix Table~\ref{tab:pareto} lists the values. LoopDelta-1456 improves GSM8K by $22.00$\,pp over Dense-1536 ($77.33\%$ vs.\ $55.33\%$) with $5.2\%$ fewer bits. At 1,456 bits the proxy selects $b_a{=}3$, $\{3,2,2\}$, $g{=}64$. Its KL of 0.0618 is 19.1\% below the calibrated uniform choice ($0.0764$, $g{=}32$) and 31.9\% below UnifRes-1456 ($0.0907$, $g{=}64$). The paired GSM8K evaluation uses UnifRes-1456. The selected schedule solves 20 questions that this baseline misses and misses 23 that it solves ($232$ vs.\ $235$ correct, $p{=}0.761$). At 1,328 bits, our criterion in Eq.~\eqref{eq:transfer} predicts against moving a bit from a three-bit anchor (score $0.34{<}1$). Forcing the move raises KL ($0.1184\!\to\!0.2003$) and lowers accuracy ($77.67\%\!\to\!58.33\%$). Figure~\ref{fig:fragility}a compares residual and dense codecs on Ouro-1.4B across budgets.

\begin{table}[t]
\centering\footnotesize\setlength{\tabcolsep}{2.4pt}\renewcommand{\arraystretch}{1.00}
\caption{Full-benchmark greedy accuracy (\%). The full-KV UnifRes and LoopDelta rows use $g{=}32$. Prefill-only, rotated and J-Tilt results use the initial implementation. Ouro-1.4B: full-KV / prefill-only on GSM8K ($n{=}1319$) and MATH-500 ($n{=}500$); Ouro-2.6B: full-KV GSM8K ($n{=}1319$). $^{\dagger}$Joint $b_a{=}5, g{=}64$ recipe with uniform INT2 residuals. $^{\ddagger}$Unmatched cross-codec contrast: 1,152b min--max ($g{=}64$) vs.\ 1,584b ($+37.5\%$) \texttt{fp8}-affine residuals.}
\label{tab:downstream}
\begin{tabular}{@{}lcccc@{}}
\toprule
Variant & Bits & 1.4B GSM & 1.4B MATH & 2.6B GSM \\
\midrule
\input{figures/tab_downstream.tex} 
\bottomrule
\end{tabular}
\end{table}

\paragraph{Full-benchmark accuracy.} We evaluate the fixed $g{=}32$ transfer from \S\ref{sec:eval-u} on the full benchmarks. Table~\ref{tab:downstream} reports these results. At 1,584 bits the proxy selects $g{=}64$ on both Ouro models, so these comparisons isolate the transfer at fixed group size. The residual formats use 37.5\% more storage than Dense-INT2 and a different quantizer. We isolate allocation by comparing uniform and non-uniform residuals. At the same 1,584-bit budget and with the same quantizer, greedy accuracy differences between non-uniform and uniform residuals are modest and not statistically significant on Ouro-1.4B GSM8K ($-1.36$\,pp, $79.00\%\!\to\!77.63\%$, $p{=}0.197$), MATH-500 ($+0.80$\,pp, $63.60\%\!\to\!64.40\%$, $p{=}0.731$), and Ouro-2.6B GSM8K ($+0.38$\,pp, $86.81\%\!\to\!87.19\%$, $p{=}0.694$).  The small net differences mask changes on individual questions. In the same order, the transfer corrects 78, 40 and 54 previously wrong answers while losing 96, 36 and 49 previously correct ones.

\paragraph{Does KL track accuracy?} Across the 14 Ouro-1.4B configurations in Figure~\ref{fig:oracle}b ($n{=}300$), $\log_{10}\KL$ correlates with accuracy ($r{=}-0.903$, Spearman $\rho{=}-0.623$ with tied ranks). Among the six residual configurations at 1,584 bits, $r{=}0.004$. For example, LoopDelta reduces KL by a third relative to UnifRes, yet each solves 229 questions. These six points illustrate why we measure accuracy separately at each budget.

\begin{table*}[t]
\centering\footnotesize\setlength{\tabcolsep}{3.8pt}\renewcommand{\arraystretch}{1.02}
\caption{Generalized Triton non-reconstructive QK-Only and Full Flash-Decoding on RTX 6000D with \texttt{fp8-e4m3fn} metadata (all-$R$-plane parallel synthetic attention microbenchmark with pre-supplied queries across all $R$ loops; 15 warmup / 60 timed iters, binary MiB) vs.\ pre-allocated all-$R$-plane BF16 Recon. Rel.\ $L_2$ errors vs.\ exact FP32 on the same compressed cache: $9.4{\times}10^{-8}\text{--}1.1{\times}10^{-7}$ (QK), $2.4{\times}10^{-7}\text{--}1.8{\times}10^{-6}$ (Full). Saved WS: all-$R$-plane K-only / K+V buffers eliminated/layer (under causal loop-serial single-plane scratch reuse, K+V scratch scales by $1/R$: 128--256\,MiB on Ouro 16K--32K, 20.6--82.5\,MiB on Huginn 1K--4K).}
\label{tab:triton}
\begin{tabular}{@{}lccccccc@{}}
\toprule
Model & $T$ & Variant & \shortstack{Bits\\(HBM MiB)} & \shortstack{Recon (ms)\\QK / Full} & \shortstack{Fused (ms)\\QK / Full} & \shortstack{Speedup\\QK / Full} & \shortstack{Saved WS\\(MiB)} \\
\midrule
Ouro-1.4B & 16K & UnifRes (A4/R2, $g{=}32$)         & 1,584 (99.0)  & 0.509 / 1.057 & 0.494 / 0.822 & 1.03$\times$ / 1.28$\times$ & 256 / 512 \\
Ouro-1.4B & 16K & LoopDelta (322, $g{=}32$)         & 1,584 (99.0)  & 0.515 / 1.047 & 0.494 / 0.771 & 1.04$\times$ / 1.36$\times$ & 256 / 512 \\
Ouro-1.4B & 16K & \textbf{LoopDelta (322, $g{=}64$)} & \textbf{1,456 (91.0)} & 0.508 / 1.037 & \textbf{0.451 / 0.680} & \textbf{1.13$\times$ / 1.52$\times$} & 256 / 512 \\
\midrule
Ouro-1.4B & 32K & UnifRes (A4/R2, $g{=}32$)         & 1,584 (198.0) & 1.055 / 2.078 & 0.962 / 1.755 & 1.10$\times$ / 1.18$\times$ & 512 / 1,024 \\
Ouro-1.4B & 32K & LoopDelta (322, $g{=}32$)         & 1,584 (198.0) & 1.049 / 2.039 & 0.948 / 1.567 & 1.11$\times$ / 1.30$\times$ & 512 / 1,024 \\
Ouro-1.4B & 32K & \textbf{LoopDelta (322, $g{=}64$)} & \textbf{1,456 (182.0)} & 1.036 / 2.007 & \textbf{0.863 / 1.331} & \textbf{1.20$\times$ / 1.51$\times$} & 512 / 1,024 \\
\midrule
Huginn-3.5B & 1K & UnifRes-1A (A4/R2, $g{=}32$)     & 8,368 (112.4) & 0.648 / 1.227 & 0.680 / 1.071 & 0.95$\times$ / 1.15$\times$ & 330 / 660 \\
Huginn-3.5B & 1K & \textbf{LoopDelta-1A (A8/R2, $g{=}96$)} & \textbf{7,728 (103.8)} & 0.638 / 1.214 & \textbf{0.118 / 0.372} & \textbf{5.42$\times$ / 3.27$\times$} & 330 / 660 \\
Huginn-3.5B & 4K & UnifRes-1A (A4/R2, $g{=}32$)     & 8,368 (449.5) & 2.450 / 5.154 & 2.622 / 4.168 & 0.93$\times$ / 1.24$\times$ & 1,320 / 2,640 \\
Huginn-3.5B & 4K & \textbf{LoopDelta-1A (A8/R2, $g{=}96$)} & \textbf{7,728 (415.1)} & 2.427 / 5.699 & \textbf{0.349 / 1.357} & \textbf{6.96$\times$ / 4.20$\times$} & 1,320 / 2,640 \\
\bottomrule
\end{tabular}
\end{table*}

\subsection{Fused packed-INT3 Triton Flash-Decoding}
\label{sec:remark}

To test odd-bitwidth (INT3) and coarse-group ($g{\in}\{64,96\}$) execution, we build a fused Split-$K$ Triton Flash-Decoding kernel (Triton 3.9.0, PyTorch 2.15, RTX 6000D; 15 warmup / 60 timed iters) with 32-bit INT3 packing (0 pack/unpack errors across $d{\in}\{96,128\}$), byte-exact \texttt{fp8-e4m3fn} metadata, non-reconstructive K scoring (Eq.~\eqref{eq:algebra}), online softmax, and in-register V aggregation. We benchmark QK-Only and Full Flash-Decode in an \emph{all-$R$-plane parallel synthetic attention microbenchmark} (pre-supplied queries across all $R$ loops) against per-arm pre-allocated all-$R$-plane Triton-reconstruct-BF16 + SDPA. Table~\ref{tab:triton} and Appendix Table~\ref{tab:triton_full} report timings. In causal loop-serial inference where each loop's query depends on the preceding loop, reusing one reconstructed scratch plane reduces K+V workspace by $1/R$ (to 128--256\,MiB/layer on Ouro 16K--32K and 20.6--82.5\,MiB/layer on Huginn 1K--4K).

\paragraph{Context-length scaling.} On Ouro-1.4B, QK-Only breaks even near 8K--16K (4K Split-$K$ overhead gives $0.54\text{--}0.62\times$ QK-Only vs.\ $0.98\text{--}1.14\times$ Full). At 16K--32K, Full Flash-Decode reaches $1.18\text{--}1.52\times$ over reconstruction. At 32K, the 1,456-bit schedule selected above takes 1.331 vs.\ 2.007\,ms with reconstruction. Against fused UnifRes at equal storage (1,584 bits), the $g{=}32$ transfer takes 1.567 vs.\ 1.755\,ms ($1.12\times$).

\paragraph{Metadata layout, coalescing, and Passkey.} On single-anchor Huginn-3.5B ($d{=}96$), LoopDelta-1A ($g{=}96$, INT8 anchor) hits $3.27\text{--}4.20\times$ Full speedup ($2.88\text{--}3.07\times$ over fused UnifRes-1A) and eliminates an all-loop workspace of 660--2,640\,MiB/layer. Huginn's lowest KL comes from 8-anchor knapsack, whereas this single-anchor speedup reflects both $3\times$ fewer metadata groups ($d/g{=}1$ vs.\ $3$) and unit-stride \texttt{fp8} coalescing (vs.\ stride-3 at $g{=}32$; a transposed-scale layout would narrow the gap). Passkey retrieval (4K/16K) is 28/28 across BF16-Ref, UnifRes, and LoopDelta.

\subsection{Limitations}
\label{sec:limits}

The proxy targets output fidelity. At equal storage, the tested transfers show no consistent reasoning gain once $b_a\geq 3$. Uniform residuals with a four-bit anchor remain a practical default when simplicity matters. On Huginn, the single-anchor comparison depends on the quantizer, and mean KL drifts by 2.7\% across runs. We therefore treat differences below 5\% in single runs with caution.

The fused kernel uses a common format across heads. Huginn's best eight-anchor allocation varies by group, so its fidelity result and the single-anchor timing describe different configurations. Evaluating that allocation in paged serving~\citep{residualquant2026} will require kernel support for per-group formats and measurements with causally dependent queries.

%% file: figures/tab_downstream.tex
BF16-Ref & 8192 & 80.06 / 80.06 & 66.00 / 66.00 & 87.34 \\
UnifRes & 1584 & 79.00 / 79.30 & 63.60 / 66.60 & 86.81 \\
UnifRes-Rot & 1584 & 78.32 / 78.77 & 63.00 / 64.60 & 87.57 \\
LoopDelta & 1584 & 77.63 / 78.54 & 64.40 / 65.60 & 87.19 \\
LoopDelta-Rot & 1584 & 76.50 / 78.77 & 65.00 / 66.20 & 87.64 \\
J-Tilt$^{\dagger}$ & 1584 & -- & -- & 88.40 \\
Dense-INT2$^{\ddagger}$ & 1152 & 6.60 / 49.73 & 3.00 / 57.00 & 34.34 \\

%% file: sections/05_related.tex
\section{Related Work}
\label{sec:related}

\paragraph{Loop sensitivity and residual coding.} WELM~\citep{welm2026} maps per-plane sensitivity, K/V asymmetry, commit-cosine dynamics, and loop-0 outliers across Ouro and Huginn, noting dense-allocation stalls at 25--31\% bytes. ResidualQuant~\citep{residualquant2026} introduces anchor-residual coding, least-squares scaling, OptR-H rotation, $8{\times}[2,2,2,4]$ Huginn partitioning, and fixed $\{2,4\}$-bit non-reconstructive scoring (Eq.~\eqref{eq:algebra}); FlashLoop~\citep{flashloop2026} chains adjacent-loop residuals. We use the measured error after fitting each candidate's residuals to connect sensitivity to bit allocation.

\paragraph{Cell-level allocation, trained codecs, and PTQ.} LoopKV~\citep{loopkv2026} optimizes cell-level $\{2,4\}$-bit storage/reuse; LoopDelta instead couples anchor precision, residual bitwidths, and group metadata inside a residual codec (Appendix~\ref{app:knapsack}), alongside standard-transformer allocation~\citep{multialloc2026} and anchor-residual KV schemes~\citep{anchorkv2026,aquakv2025}. Trained codecs~\citep{lla2026,dla2026,hla2026,tala2026,loopvq2026} fine-tune representations, whereas LoopDelta allocates discrete bits without weight updates. LoopQuant~\citep{loopquant2026} and Loopy~\citep{loopy2026} quantize weights/activations; local affine quantization~\citep{localaffine2026} and FlagRot~\citep{flagrot2026} study dense low-bit error.

%% file: sections/06_conclusion.tex
\section{Conclusion}
\label{sec:conclusion}

The value of an extra bit depends on how much error remains after prediction from the anchor and how strongly that error affects the output. LoopDelta measures these two quantities separately, reusing the model's sensitivity to each loop while recomputing residuals for each candidate. This distinction explains why the first loop benefits from an extra bit on Ouro-1.4B while uniform residuals minimize the tested KL at the same 1,584-bit budget on Ouro-2.6B.

Across ten Ouro candidate pools, exhaustive scoring on the same calibration text changed none of our choices. The three misses on held-out text therefore point to a practical question for future work. Can a more representative calibration sample improve selection at the larger budgets? For applications that depend on exact answers, we recommend checking task accuracy directly after selecting a configuration for fidelity.

%% file: sections/07_appendix.tex
\setcounter{dbltopnumber}{3}
\renewcommand{\dbltopfraction}{0.90}
\renewcommand{\topfraction}{0.90}
\renewcommand{\textfraction}{0.06}
\renewcommand{\floatpagefraction}{0.85}
\renewcommand{\dblfloatpagefraction}{0.85}
\setlength{\textfloatsep}{5pt plus 2pt minus 2pt}
\setlength{\dbltextfloatsep}{5pt plus 2pt minus 2pt}
\setlength{\floatsep}{4pt plus 2pt minus 2pt}
\setlength{\dblfloatsep}{4pt plus 2pt minus 2pt}

\section{Codec Implementation and Port Fidelity}
\label{app:codec}

\paragraph{Residual codec port.} We port the released ResidualQuant calibration and quantization code (MIT license) into a single-process harness. For each $(\text{layer},\text{head},\mathrm{K|V})$ group, $Z\in\mathbb{R}^{T\times R\times d}$ is captured after RoPE; the anchor is the last loop; the anchor is quantized with per-group min--max affine quantization at $b_a$ bits; each residual is formed with the per-token least-squares coefficient $c_{tr}=\langle Z[t,r],\hat Z[t,a]\rangle/\lVert\hat Z[t,a]\rVert^2$, quantized at $b_r$ bits, and added back. Group scales and offsets are rounded to \texttt{fp8-e4m3}, and the bit ledger counts two 8-bit values (16 bits total) per group (scale, offset) and one 16-bit least-squares coefficient per residual token. Rotated variants apply a fixed Hadamard matrix to the residual before quantization and invert it after dequantization.

\paragraph{Known deviations from the reference implementation.} Three deviations are deliberate and conservative for the residual codecs. (i)~We use a generic Hadamard rotation instead of the calibrated OptR-H rotation; calibration would improve the residual codec, not low-rank baselines. (ii)~We do not apply per-channel key-mean centering before quantization. (iii)~KL evaluations run a PyTorch reference path instead of vLLM serving kernels. The initial implementation could use bounds absent from the bitstream. For the allocation study we decode from stored metadata alone and round the coefficient before forming each residual. We report the earlier low-rank comparison separately in Table~\ref{tab:family}. The allocation sweep and the full-KV UnifRes and LoopDelta comparisons use a \emph{bitstream-exact} codec (no unstored post-decode bound clamping; 16-bit \texttt{fp16} least-squares scalar $c_{tr}$ quantized before residual formation, matching Eq.~\eqref{eq:bits}), verified on real Ouro-1.4B (24 layers) and Huginn-3.5B (32 loops) KV caches with exact serialized byte counts and 0 discordant BF16 elements across both PyTorch unpacking and the Triton reconstruction kernel.

\paragraph{Leakage-free SVD-Weighted calibration.} Early evaluations estimated SVD-Weighted loop weights from evaluation blocks; we replace that baseline with SVD-Weighted ($\mathrm{AW}_{\mathrm{calib}}$), calibrated strictly on disjoint training blocks ($\KL{=}2.713$, p99~$12.199$ vs.\ SVD-Joint $3.440$ / $13.415$), eliminating evaluation leakage while preserving the $44\text{--}71\times$ family gap.

\paragraph{Residual-energy diagnostic.} The values $\rho_r^2$ in \S\ref{sec:method-law} are measured on four calibration blocks: the anchor is the last loop quantized at INT4 with $g{=}32$ under the bitstream-exact codec, and we compute
{\begin{equation}
1{-}\rho_r^2 = \sum \|z_i{-}c_i\mathrm{ref}_i\|_2^2 / \sum \|z_i\|_2^2.\label{eq:energyfraction}
\end{equation}}
This is the exact uncentered energy-weighted least-squares residual fraction summed over tokens, layers, heads, K and V (matching exact vs.\ \texttt{fp16} $c_{tr}$ to $<3{\times}10^{-8}$).

\paragraph{Injection and dense baselines.} We replace the model's cache object with a reconstructed cache and rerun the same prefix; BF16-Ref is verified as a bitwise no-op on logits. In Table~\ref{tab:downstream}, Dense-INT2 uses unclipped min--max quantization ($g{=}64$, 1,152 bits); in the controlled comparison shown in Figure~\ref{fig:pareto} and Table~\ref{tab:pareto}, all dense and residual arms use the identical \texttt{fp8}-scale affine quantizer.

\section{Bit Accounting and the Equal-Payload Comparison}
\label{app:bits}

Table~\ref{tab:bits} lists the exact ledger for Ouro configurations following Eq.~\eqref{eq:bits} (bits/el divide by $Rd{=}512$). Dense baselines use $R(db+(d/g)16)$ with no least-squares coefficient.

\begin{table}[ht]
\centering\footnotesize\setlength{\tabcolsep}{0pt}\renewcommand{\arraystretch}{0.86}
\caption{Bit ledger for Ouro-1.4B ($R{=}4$, $d{=}128$, K and V accounted separately). All residual variants include \texttt{fp8} scale/offset and a 16-bit LS coefficient per residual.}
\label{tab:bits}
\begin{tabular*}{\columnwidth}{@{\extracolsep{\fill}}lcccc@{}}
\toprule
variant & $b_a$ & $\{b_r\}$ & $g$ & bits/group \\
\midrule
UnifRes, UnifRes-Rot & 4 & 2,2,2 & 32 & 1584 \\
LoopDelta, LoopDelta-Rot & 3 & 3,2,2 & 32 & 1584 \\
SVD-Joint, SVD-Weighted & -- & -- & -- & 1584$^\dagger$ \\
UnifRes-Lite & 3 & 2,2,2 & 64 & 1328 \\
Res2-Late3 & 2 & 2,2,3 & 64 & 1328 \\
Res2-g32 & 2 & 2,2,2 & 32 & 1328 \\
Res2-g64 & 2 & 2,2,2 & 64 & 1200 \\
Dense2-g32 & 2 & 2,2,2 & 32 & 1280 \\
Dense2-g64 & 2 & 2,2,2 & 64 & 1152 \\
Dense2-g16 & 2 & 2,2,2 & 16 & 1536 \\
\bottomrule
\end{tabular*}
\end{table}

$^\dagger$Payload only. SVD-Joint and SVD-Weighted also store a $512{\times}99$ projection per group (101,376 bytes in BF16), amortizing to another 99 scalar-equivalents/token at 512 tokens ($\sim$3,168 bits/group, $2\times$ UnifRes) and 12 scalar-equivalents at 4,096 tokens ($\sim$1,782 bits, $+12.5\%$).

\section{Splits, Statistics, and Reproducibility}
\label{app:stats}

\paragraph{Splits.} Ouro calibration uses 32 WikiText-2 train blocks of 512 tokens; evaluation uses 16 test blocks. Huginn fits allocation weights on sequences 0--2 and evaluates on both the 5-sequence diagnostic subset (3--7) and the full $n{=}32$ disjoint held-out suite (3--34). Sensitivity probes use eight train blocks, never a test block.

\paragraph{Statistics.} For paired comparisons we report mean per-sequence difference, improving-sequence counts, and 95\% paired $t$-intervals over sequences ($\text{ddof}{=}1$); for skewed $n{=}32$ Huginn sequences we also report medians, IQRs, 95\% $t$-intervals, and continuity-corrected two-sided Wilcoxon signed-rank $p$-values (normal approximation). Resampling the 16 paired Ouro-1.4B blocks (20,000 replicates, seed 0) gives 95\% percentile intervals for the change in mean KL from UnifRes to LoopDelta of $[-0.0322,-0.0109]$ without rotation and $[-0.0149,-0.0020]$ with rotation. Downstream accuracy uses the exact two-sided McNemar test on discordant pairs.

\paragraph{Run-to-run noise.} Ouro reruns are bit-identical at reported precision. Huginn (32 loops) shows 2.7\% mean drift in KL between independent runs (up to 28\% on one sequence), so sub-5\% single-run Huginn differences are treated as noise-level.

\begin{table*}[!t]
\centering\footnotesize\setlength{\tabcolsep}{0pt}\renewcommand{\arraystretch}{0.87}
\caption{Huginn-3.5B single-anchor evaluation across $n{=}32$ disjoint 512-token WikiText-2 blocks (sequences 3--34; calibration strictly on 0--2; unclipped float64 min--max quantizer; KL $\times 10^{-3}$). Paired differences, 95\% $t$-CIs, wins, and continuity-corrected two-sided Wilcoxon $p$ are relative to UnifRes-1A (8,368 bits). $^{\dagger}$Iso-budget vs.\ Anchor8-g96: $-9.45\%$ KL, 23/32 wins, Wilcoxon $p{=}0.055$.}
\label{tab:huginn32}
\begin{tabular*}{\textwidth}{@{\extracolsep{\fill}}lccccccc@{}}
\toprule
Variant & Bits ($\Delta$\%) & Mean $\pm$ SD & Median (IQR) & $\Delta$ KL & 95\% CI ($\times 10^{-3}$) & Wins & Wilcoxon $p$ \\
\midrule
UnifRes-1A (A4-g32) & 8,368 (0.0\%) & $2.87 \pm 1.07$ & 2.57 (0.88) & ref. & ref. & \textendash & \textendash \\
CoarsenOnly (A4-g96) & 7,344 ($-12.2\%$) & $4.45 \pm 1.78$ & 3.80 (2.40) & $+55.3\%$ & $[+1.00, +2.17]$ & 2/32 & $2.93{\times}10^{-5}$ \\
Anchor5 (A5-g96) & 7,440 ($-11.1\%$) & $3.65 \pm 1.90$ & 2.92 (2.21) & $+27.2\%$ & $[+0.16, +1.40]$ & 8/32 & 0.0024 \\
Anchor8-g96 (static) & 7,728 ($-7.6\%$) & $3.07 \pm 1.62$ & 2.62 (1.79) & $+6.95\%$ & $[-0.34, +0.74]$ & 17/32 & 0.8443 \\
Knapsack-PG@7728$^{\dagger}$ & 7,728 ($-7.6\%$) & $2.78 \pm 1.35$ & 2.17 (1.77) & $-3.16\%$ & $[-0.63, +0.45]$ & 23/32 & 0.169 \\
\textbf{Knapsack-PG@8000} & \textbf{8,000 ($-4.4\%$)} & $\mathbf{2.61 \pm 1.10}$ & \textbf{2.31 (1.53)} & $\mathbf{-9.05\%}$ & $[-0.67, +0.15]$ & \textbf{25/32} & \textbf{0.0077} \\
\bottomrule
\end{tabular*}
\end{table*}

\section{Sensitivity Profiles on Held-Out Blocks}
\label{app:profiles}

Running the same $\sigma{=}0.5$ perturbation probe on held-out evaluation blocks reproduces all three shapes. Ouro-1.4B: $[0.547,0.277,0.233,0.340]$ (SE $[0.028,0.012,0.012,0.012]$, 16 blocks), loop~0 at $2.35\times$ minimum. Ouro-2.6B: $[0.176,0.163,0.149,0.342]$ (SE $[0.028,0.024,0.016,0.019]$, 8 blocks), first three within 18\% and last $2.30\times$ minimum. Huginn-3.5B: $[0.0041,0.0022,0.0039,0.0605]$ (SE $[0.0008,0.0010,0.0021,0.0026]$, 8 blocks), last block 15--28$\times$ the first three. Independent probe reruns reproduce Ouro exactly and Huginn within 6.2\%.

\section{Iterative Dynamics Behind the Shapes}
\label{app:dynamics}

\begin{figure}[ht]
\centering
\includegraphics[width=0.58\columnwidth]{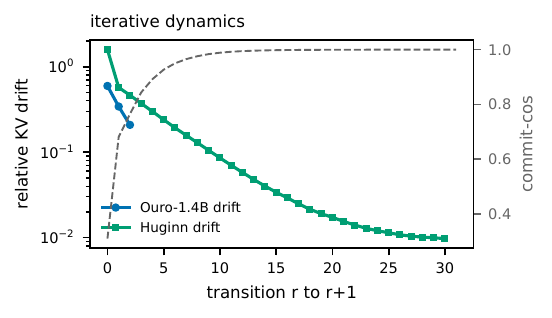}
\caption{Relative KV drift per transition and Huginn's commit-cosine. Ouro keeps rewriting state; Huginn converges.}
\label{fig:drift}
\end{figure}

Figure~\ref{fig:drift} shows how quickly each model rewrites its recurrent KV state. Ouro-1.4B updates state at every transition (drift $0.595, 0.342, 0.209$; commit-cosine $0.73, 0.90, 0.97, 1.0$). Huginn-3.5B decays geometrically (drift $1.58\!\to\!0.16$ by loop~8 $\to\!0.010$ by loop~30; commit-cosine $0.999$ by loop~21), so early errors are recomputed away while the committed last loop carries the output.

\section{Per-Sequence Results}
\label{app:perseseq}

Table~\ref{tab:perseseq} lists per-sequence closed-loop KL for Ouro-1.4B (16 blocks) and the 5-sequence Huginn diagnostic subset (3--7).

\begin{table}[ht]
\centering\footnotesize\setlength{\tabcolsep}{0pt}\renewcommand{\arraystretch}{0.83}
\caption{Per-sequence closed-loop KL. Ouro-1.4B: 16 held-out blocks; Tilt-L1/L2 give the extra residual bit to loop~1/loop~2. Huginn-3.5B: held-out sequences 3--7 (A8-g96 denotes Anchor8-g96). The Huginn rows use the unified \texttt{fp8} quantizer from Table~\ref{tab:huginn_ma}. Table~\ref{tab:huginn} reports the earlier unclipped run on the same sequence IDs.}
\label{tab:perseseq}
\begin{tabular*}{\columnwidth}{@{\extracolsep{\fill}}lcccccc@{}}
\toprule
 & \multicolumn{4}{c}{Ouro-1.4B} & \multicolumn{2}{c}{Huginn-3.5B} \\
seq & UnifRes & LoopDelta & Tilt-L1 & Tilt-L2 & UnifRes & A8-g96 \\
\midrule
\input{figures/tab_perseq.tex} 
\bottomrule
\end{tabular*}
\end{table}

\begin{figure*}[!t]
\centering
\includegraphics[width=0.73\textwidth]{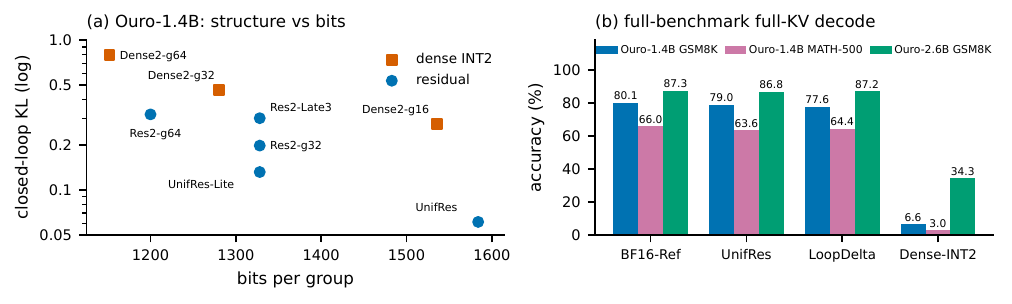}
\caption{(a)~Ouro-1.4B closed-loop KL under the same affine quantizer for dense INT2 (1,152--1,536b) and residual codecs (1,200--1,584b). (b)~Full-benchmark full-KV decoding accuracy on Ouro-1.4B GSM8K ($n{=}1319$), MATH-500 ($n{=}500$), and Ouro-2.6B GSM8K ($n{=}1319$), comparing 1,584b residual variants against 1,152b Dense-INT2.}
\label{fig:fragility}
\end{figure*}

\begin{table*}[!t]
\centering\footnotesize\setlength{\tabcolsep}{0pt}\renewcommand{\arraystretch}{0.86}
\caption{Cross-loop complex RoPE phase diagnostic (4/4 negative verdicts). Non-real phase is negligible (anchor median 0.001--0.028\,rad, PCA1 within 0.001\,rad) and complex phase cuts held-out Key MSE by only 2.34--5.06\% over real-scalar baselines.}
\label{tab:loopgauge}
\begin{tabular*}{\textwidth}{@{\extracolsep{\fill}}llcccc@{}}
\toprule
Model & Domain & Anchor $\phi_{\mathrm{nonreal}}$ med.\ (p75) & Complex vs.\ Real MSE & RealPCA-$r_1$/$r_2$ MSE & Key KL ($r_1\to r_2$) \\
\midrule
\input{figures/tab_loopgauge.tex} 
\bottomrule
\end{tabular*}
\end{table*}

\section{Codec Family, Rotation, and Ouro-2.6B Tables}
\label{app:family-rotation}

\begin{figure}[ht]
\centering
\includegraphics[width=0.58\columnwidth]{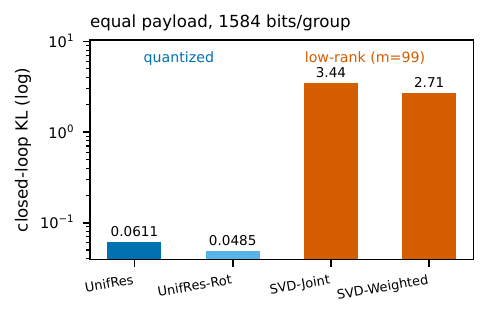}
\caption{Equal-payload family verdict (Ouro-1.4B, 1,584 bits/group). The two low-rank baselines are 44--71$\times$ above the quantized residual variants.}
\label{fig:family}
\end{figure}

Tables~\ref{tab:family}, \ref{tab:rotation}, and~\ref{tab:ouro26} and Figure~\ref{fig:family} provide the complete numerical backing for \S\ref{sec:eval-c1}--\ref{sec:eval-flat}.

\paragraph{Comparison with low-rank codecs.} Appendix Table~\ref{tab:family} reports results for the initial implementation at 1,584 payload bits per group on Ouro-1.4B. At this budget, residual coding reaches KL 0.0611 (UnifRes) and 0.0485 (UnifRes-Rot), whereas SVD-Joint and leak-free calibration-weighted SVD-Weighted ($\mathrm{AW}_{\mathrm{calib}}$, $m{=}99$) reach 3.440 and 2.713 ($\text{p99}{=}12.199$), i.e.\ 44--71$\times$ higher KL even excluding SVD's $512{\times}99$ basis ($\sim 2\times$ budget at 512 tokens; Appendix~\ref{app:bits}). Without training, residual coding substantially outperforms the evaluated low-rank baselines at $\sim 3\bitel$ (distilled low-rank codecs~\citep{lla2026} require retraining).

\begin{table}[ht]
\centering\footnotesize\setlength{\tabcolsep}{0pt}\renewcommand{\arraystretch}{0.86}
\caption{Initial implementation at equal payload (Ouro-1.4B, 1,584 bits/group). Ratios are relative to UnifRes-Rot.}
\label{tab:family}
\begin{tabular*}{\columnwidth}{@{\extracolsep{\fill}}llccc@{}}
\toprule
Variant & Codec & Bits & KL & Ratio \\
\midrule
\input{figures/tab_family.tex} 
\bottomrule
\end{tabular*}
\end{table}

\begin{table}[ht]
\centering\footnotesize\setlength{\tabcolsep}{0pt}\renewcommand{\arraystretch}{0.86}
\caption{Ouro-2.6B closed-loop KL (initial port). Residual variants share 1,584 bits/group; dense INT2 baselines use their own budgets. Both directional tilts lose to UnifRes.}
\label{tab:ouro26}
\begin{tabular*}{\columnwidth}{@{\extracolsep{\fill}}lccc@{}}
\toprule
Variant & Config ($b_a$ / $\{b_r\}$) & Bits & KL \\
\midrule
\input{figures/tab_ouro26.tex} 
\bottomrule
\end{tabular*}
\end{table}

\begin{table*}[!t]
\centering\footnotesize\renewcommand{\arraystretch}{0.86}
\begin{minipage}[t]{0.475\textwidth}
\centering
\caption{Strict iso-quantizer Ouro-1.4B Pareto frontier across 16-block held-out KL and full-KV GSM8K ($n{=}300$, strict / flexible \%; identical \texttt{fp8}-scale affine quantizer).}
\label{tab:pareto}
\setlength{\tabcolsep}{0pt}
\begin{tabular*}{\textwidth}{@{\extracolsep{\fill}}llccc@{}}
\toprule
Variant & Config ($b_a,\{b_r\},g$) & Bits & KL & GSM8K \\
\midrule
BF16-Ref & unquantized & 8,192 & 0 & 79.33/79.67 \\
\midrule
Dense-1664 & $[3,2,3,3], 32$ & 1,664 & 0.1233 & 67.67/68.33 \\
Dense-1536 & $[3,2,2,3], 32$ & 1,536 & 0.1789 & 55.33/56.67 \\
Dense-1152 & $[2,2,2,2], 64$ & 1,152 & 0.6503 & 11.00/12.33 \\
\midrule
UnifRes-1584 & $4,\{2,2,2\},32$ & 1,584 & 0.0621 & 76.33/76.67 \\
LoopDelta-1584 & $3,\{3,2,2\},32$ & 1,584 & \textbf{0.0414} & 76.33/76.67 \\
UnifRes-1456 & $4,\{2,2,2\},64$ & 1,456 & 0.0907 & \textbf{78.33}/\textbf{78.67} \\
LoopDelta-1456 & $3,\{3,2,2\},64$ & 1,456 & \textbf{0.0618} & 77.33/78.00 \\
UnifRes-1328 & $3,\{2,2,2\},64$ & 1,328 & 0.1184 & 77.67/78.00 \\
LoopDelta-1328 & $2,\{3,2,2\},64$ & 1,328 & 0.2003 & 58.33/60.33 \\
UnifRes-1200 & $2,\{2,2,2\},64$ & 1,200 & 0.2674 & 53.67/56.33 \\
\bottomrule
\end{tabular*}
\end{minipage}\hfill
\begin{minipage}[t]{0.505\textwidth}
\centering
\caption{Three-seed sampling with the initial implementation (\%, $T{=}0.6$, top-$p{=}0.95$, $n{=}200$/seed, full-KV) on Ouro-1.4B GSM8K, with per-seed paired deltas (pp) vs.\ matched uniform residual coding.}
\label{tab:sample}
\setlength{\tabcolsep}{0pt}
\begin{tabular*}{\textwidth}{@{\extracolsep{\fill}}lccccc@{}}
\toprule
Variant & s1 & s2 & s3 & Mean$\pm$SD & $\Delta$ (pp) \\
\midrule
\input{figures/tab_sample.tex} 
\bottomrule
\end{tabular*}
\vspace{4pt}
\caption{Rotation ablation with the bitstream-exact codec (Ouro-1.4B, 16 held-out blocks, 1,584 bits/group).}
\label{tab:rotation}
\setlength{\tabcolsep}{0pt}
\begin{tabular*}{\textwidth}{@{\extracolsep{\fill}}lc@{}}
\toprule
variant & closed-loop KL \\
\midrule
\input{figures/tab_rotation.tex} 
\bottomrule
\end{tabular*}
\end{minipage}
\end{table*}

\begin{table*}[!t]
\centering\footnotesize\setlength{\tabcolsep}{0pt}\renewcommand{\arraystretch}{0.86}
\caption{Additional context-length rows ($T{=}4\text{K}, 8\text{K}$ Ouro-1.4B; $T{=}2\text{K}$ Huginn-3.5B) from the same RTX 6000D \texttt{fp8}-metadata Triton benchmark as Table~\ref{tab:triton} (per-arm pre-allocated Recon BF16 + default PyTorch SDPA; median of 60 CUDA-event iterations after 15 warmups with device synchronization; relative $L_2$ error $\|\hat{y}{-}y\|_2/\|y\|_2$ vs.\ exact FP32 reference; theoretical $3\times$ fewer metadata groups at $g{=}96$ vs.\ $32$).}
\label{tab:triton_full}
\begin{tabular*}{\textwidth}{@{\extracolsep{\fill}}lccccccc@{}}
\toprule
Model & $T$ & Variant & Bits (MiB) & Recon QK/Full & Fused QK/Full & Speedup & Saved (MiB) \\
\midrule
Ouro-1.4B & 4K & UnifRes (A4/R2, $g{=}32$)         & 1,584 (24.8)  & 0.083 / 0.228 & 0.154 / 0.233 & 0.54$\times$ / 0.98$\times$ & 64 / 128 \\
Ouro-1.4B & 4K & LoopDelta (322, $g{=}32$)         & 1,584 (24.8)  & 0.090 / 0.236 & 0.155 / 0.227 & 0.58$\times$ / 1.04$\times$ & 64 / 128 \\
Ouro-1.4B & 4K & LoopDelta (322, $g{=}64$)         & 1,456 (22.8)  & 0.090 / 0.234 & 0.144 / 0.205 & 0.62$\times$ / 1.14$\times$ & 64 / 128 \\
\midrule
Ouro-1.4B & 8K & UnifRes (A4/R2, $g{=}32$)         & 1,584 (49.5)  & 0.244 / 0.508 & 0.269 / 0.426 & 0.90$\times$ / 1.19$\times$ & 128 / 256 \\
Ouro-1.4B & 8K & LoopDelta (322, $g{=}32$)         & 1,584 (49.5)  & 0.250 / 0.515 & 0.268 / 0.408 & 0.93$\times$ / 1.26$\times$ & 128 / 256 \\
Ouro-1.4B & 8K & LoopDelta (322, $g{=}64$)         & 1,456 (45.5)  & 0.248 / 0.514 & 0.248 / 0.363 & 1.00$\times$ / 1.42$\times$ & 128 / 256 \\
\midrule
Huginn-3.5B & 2K & UnifRes-1A (A4/R2, $g{=}32$)    & 8,368 (224.7) & 1.234 / 2.411 & 1.328 / 2.102 & 0.93$\times$ / 1.15$\times$ & 660 / 1,320 \\
Huginn-3.5B & 2K & LoopDelta-1A (A8/R2, $g{=}96$)  & 7,728 (207.5) & 1.227 / 2.407 & 0.193 / 0.696 & 6.36$\times$ / 3.46$\times$ & 660 / 1,320 \\
\bottomrule
\end{tabular*}
\end{table*}

\section{Single-Anchor Huginn and Per-Group Refinement}
\label{app:knapsack}

On Ouro-1.4B, per-group allocation reaches mean KL 0.0389 at 1,573 bits per group on average. The fixed $g{=}32$ loop-level transfer at 1,584 bits reduces KL from 0.0621 to 0.0414, or 89\% of that reduction. Per-group allocation improves on the transfer on 9 of 16 blocks (paired difference $-0.0025$, 95\% interval $[-0.0069,+0.0019]$).

Under a single global anchor ($|\mathcal{A}|{=}1, M{=}32$), we use the unclipped float64 min--max quantizer. Tables~\ref{tab:huginn} and~\ref{tab:huginn32} in Appendix~\ref{app:knapsack} report the results. Coarsening alone (A4-g96) degrades $n{=}32$ held-out KL by $+55.3\%$ ($p{=}2.93{\times}10^{-5}$), static Anchor8-g96 recovers 87.4\% of that penalty at $-7.6\%$ bits ($+6.95\%$, $p{=}0.844$), and leak-free per-group knapsack lowers KL by $9.45\%$ vs.\ Anchor8-g96 at equal 7,728 bits ($p{=}0.055$) and, at 8,000 bits, lowers KL by $9.05\%$ vs.\ 8,368-bit UnifRes-1A (Wilcoxon $p{=}0.0077$, 25/32 wins; paired mean-difference 95\% CI $[-0.67,+0.15]{\times}10^{-3}$ includes zero, whereas Wilcoxon indicates a significant signed-rank gain).

On Huginn-3.5B single-anchor codecs, Table~\ref{tab:huginn} reports the 5-sequence diagnostic subset (sequences 3--7, plus WikiText PPL where Anchor8-g96 matches BF16-Ref at 20.29 vs.\ 20.30/20.33 and saturates 48/48 answer-span CE ranking), while Table~\ref{tab:huginn32} reports all $n{=}32$ disjoint held-out blocks (sequences 3--34) under the unclipped float64 min--max quantizer of our initial port. Switching to the unified \texttt{fp8}-clipped affine quantizer in Table~\ref{tab:huginn_ma} shifts UnifRes-1A from $2.87{\times}10^{-3}$ to $3.34{\times}10^{-3}$ and changes the relative KL difference for Anchor8-g96 versus UnifRes-1A from $+6.95\%$ to $-7.17\%$ ($p{=}0.0081$).

\begin{table}[ht]
\centering\footnotesize\setlength{\tabcolsep}{0pt}\renewcommand{\arraystretch}{0.85}
\caption{Huginn-3.5B single-anchor diagnostic subset (sequences 3--7). Top: closed-loop KL ($\times 10^{-3}$). Bottom: WikiText perplexity.}
\label{tab:huginn}
\begin{tabular*}{\columnwidth}{@{\extracolsep{\fill}}lcc@{}}
\toprule
variant & bits/group & KL or PPL \\
\midrule
\input{figures/tab_huginn.tex} 
\bottomrule
\end{tabular*}
\end{table}

\section{Retired Low-Rank Residual Variants}
\label{app:retired}

An earlier iteration tested anchor-conditioned low-rank residuals against SVD-Joint. Two outcomes retired that branch: (i)~a soft rank-reduced anchor lost at every budget to both joint SVD and raw-anchor baselines, showing anchoring requires lossless or high-bit anchors; (ii)~loop-weighted joint SVD improved unweighted SVD by 7--19\% at 192--384 scalars, motivating inclusion of SVD-Weighted in Table~\ref{tab:family}.

\section{Iso-Quantizer Pareto Table, Fragility Figure, and Multi-Seed Sampling}
\label{app:sampling}

Table~\ref{tab:pareto} lists the values plotted in Figure~\ref{fig:pareto}, and Figure~\ref{fig:fragility} shows the KL dose--response and full-benchmark downstream collapse behind Table~\ref{tab:downstream}. Table~\ref{tab:sample} reports 3-seed temperature sampling ($T{=}0.6$, top-$p{=}0.95$, $n{=}200$/seed, full-KV) on Ouro-1.4B GSM8K, where all 1,584-bit residual variants stay within 1.0--2.3 points of BF16-Ref (74.00\%) and matched-budget non-uniform vs.\ uniform deltas flip sign across seeds ($+0.50 / +2.00 / -4.50$\,pp, $p{=}1.000 / 0.6587 / 0.2221$; rotated $+1.00 / +2.00 / -3.00$\,pp, $p{=}0.8714 / 0.6271 / 0.4408$).

\paragraph{Audit of early 200-problem prefill-only runs.} An earlier prefill-only $n{=}200$ protocol omitted stop strings and used a non-nested boxed regex, depressing BF16 accuracy to 38.5\% (GSM8K) and 7.5\% (MATH-500). Adding stop-string truncation on the same 200-problem 4-shot prefill-only prompt restores BF16-Ref to 72.50\%, UnifRes 71.50\%, UnifRes-Rot 72.50\%, LoopDelta-Rot 71.50\%, and LoopDelta 68.50\%. Dense-INT2 scores 39.00\%, 33.50 points below BF16-Ref.

\section{Cross-Loop Complex RoPE Phase Diagnostic (Negative Result)}
\label{app:loopgauge}

Because the residual codec predicts non-anchor keys from the post-RoPE anchor via a \emph{real} scalar $c_{tr}{\in}\mathbb{R}$, we test whether cross-loop keys show systematic complex phase rotations within each 2D RoPE frequency plane $f$ that would enable a $U(1)$-equivariant complex gauge $z_{r,f}{\in}\mathbb{C}$~\citep{gaugerope2026}. On Ouro-1.4B (split-half RoPE; 32/16 WikiText-2 and 16/16 GSM8K-CoT) and Huginn-3.5B (interleaved RoPE, slots 2--129; 4/4 WikiText-2 and 8/8 GSM8K-CoT), we fit the complex Hermitian Gram matrix $C$ on training text and measure real-axis angular distance $\phi_{\mathrm{nonreal}}$:
{\small
\begin{equation}
C_{ab} = \sum_{t} \overline{k_{t,a}}\,k_{t,b}, \;
\phi_{\mathrm{nonreal}}(z) = \mathrm{atan2}\bigl(|\mathrm{Im}(z)|,|\mathrm{Re}(z)|\bigr).
\label{eq:loopgauge}
\end{equation}}
Table~\ref{tab:loopgauge} reports negative results in all four settings. The non-real phase is tiny (0.001--0.028\,rad, far below 0.2\,rad) and complex $U(1)$ phases cut Key MSE by only 2.34--5.06\% over real-scalar baselines, providing empirical support for real-scalar sharing in the evaluated models. Secondarily, purely real per-frequency loop-PCA captures 98.8\% of Ouro-1.4B key energy at rank~2 on WikiText-2 (Key-only KL $0.200\!\to\!0.023$; 98.7\% and $0.125\!\to\!0.025$ on GSM8K-CoT) and 99.4\% of Huginn key energy at rank~4 (0.0062 relative MSE on WikiText-2).

\section{Complete Triton Flash-Decoding Context-Length Sweep}
\label{app:triton}

Table~\ref{tab:triton_full} records the remaining context lengths ($T{=}4\text{K}, 8\text{K}$ on Ouro-1.4B; $T{=}2\text{K}$ on Huginn-3.5B) from our generalized \texttt{fp8}-metadata Triton Flash-Decoding benchmark (\S\ref{sec:remark}), showing the short-context Split-$K$ launch overhead on Ouro 4K QK-Only ($0.54\text{--}0.62\times$ vs.\ K-only BF16 Recon) and monotone crossover as context length grows.

%% file: figures/tab_perseq.tex
1 & 0.0718 & 0.0548 & 0.1052 & 0.1089 & & \\
2 & 0.0851 & 0.0476 & 0.0701 & 0.0745 & & \\
3 & 0.0576 & 0.0586 & 0.0649 & 0.0693 & & \\
4 & 0.0619 & 0.0405 & 0.0610 & 0.0669 & & \\
5 & 0.0478 & 0.0349 & 0.0511 & 0.0536 & & \\
6 & 0.0358 & 0.0280 & 0.0520 & 0.0555 & & \\
7 & 0.0465 & 0.0307 & 0.0699 & 0.0737 & & \\
8 & 0.0262 & 0.0312 & 0.0451 & 0.0456 & & \\
9 & 0.0292 & 0.0339 & 0.0327 & 0.0329 & & \\
10 & 0.0434 & 0.0342 & 0.0487 & 0.0610 & & \\
11 & 0.0934 & 0.0382 & 0.1233 & 0.1215 & & \\
12 & 0.0909 & 0.0563 & 0.0984 & 0.1054 & & \\
13 & 0.1368 & 0.0554 & 0.1245 & 0.1289 & & \\
14 & 0.0557 & 0.0502 & 0.0723 & 0.0746 & & \\
15 & 0.0572 & 0.0357 & 0.0604 & 0.0594 & & \\
16 & 0.0547 & 0.0326 & 0.0630 & 0.0543 & & \\
\midrule
3 & & & & & 0.00188 & 0.00150 \\
4 & & & & & 0.00223 & 0.00167 \\
5 & & & & & 0.00392 & 0.00379 \\
6 & & & & & 0.00311 & 0.00264 \\
7 & & & & & 0.00446 & 0.00317 \\

%% file: figures/tab_loopgauge.tex
Ouro-1.4B & WikiText-2 & 0.026 (p75 0.066) & $-4.6\%$ / $-4.2\%$ & 0.0444 / 0.0117 & 0.200 $\to$ 0.023 \\
Ouro-1.4B & GSM8K-CoT & 0.028 (p75 0.066) & $-4.5\%$ / $-4.0\%$ & 0.0469 / 0.0128 & 0.125 $\to$ 0.025 \\
Huginn-3.5B & WikiText-2 & 0.001 (p75 0.005) & $-2.4\%$ / $-2.3\%$ & 0.0362 / 0.0166 & -- \\
Huginn-3.5B & GSM8K-CoT & 0.003 (p75 0.013) & $-5.1\%$ / $-5.1\%$ & 0.0438 / 0.0208 & -- \\

%% file: figures/tab_family.tex
UnifRes & residual, no rot & 1584 & 0.0611 & 1.26$\times$ \\
UnifRes-Rot & residual + Hadamard & 1584 & 0.0485 & 1.0$\times$ \\
SVD-Joint & joint SVD & 1584 & 3.440 & 71.0$\times$ \\
SVD-Weighted & loop-weighted SVD & 1584 & 2.713 & 56.0$\times$ \\

%% file: figures/tab_ouro26.tex
UnifRes & 4 / 2,2,2 & 1584 & 0.0184 \\
U-Tilt & 3 / 3,2,2 & 1584 & 0.0228 \\
J-Tilt & 5 / 2,2,2, g=64 & 1584 & 0.0230 \\
Dense2-g64 & 2 / 2,2,2, g=64 & 1152 & 0.3512 \\
Dense2-g32 & 2 / 2,2,2, g=32 & 1280 & 0.2018 \\
Dense2-g16 & 2 / 2,2,2, g=16 & 1536 & 0.1137 \\

%% file: figures/tab_sample.tex
BF16-Ref & 74.5 & 73.0 & 74.5 & 74.00 $\pm$ 0.87 & -- \\
UnifRes & 71.5 & 70.0 & 75.5 & 72.33 $\pm$ 2.84 & -- \\
UnifRes-Rot & 73.5 & 71.0 & 74.5 & 73.00 $\pm$ 1.80 & -- \\
LoopDelta & 72.0 & 72.0 & 71.0 & 71.67 $\pm$ 0.58 & $+0.50$ / $+2.00$ / $-4.50$ \\
LoopDelta-Rot & 74.5 & 73.0 & 71.5 & 73.00 $\pm$ 1.50 & $+1.00$ / $+2.00$ / $-3.00$ \\

%% file: figures/tab_rotation.tex
UnifRes (uniform, no rot) & 0.0621 \\
UnifRes-Rot (uniform, Hadamard) & 0.0509 \\
LoopDelta (tilt, no rot) & 0.0414 \\
LoopDelta-Rot (tilt, Hadamard) & 0.0430 \\

%% file: figures/tab_huginn.tex
UnifRes-1A (ref.) & 8368 & 2.568 \\
Anchor5-g96 & 7440 & 2.390 \\
Anchor8-g96 & 7728 & 2.188 \\
Heuristic-J & 8240 & 2.510 \\
Knapsack-PG & 8000 & 2.355 \\
\midrule
BF16-Ref & -- & PPL 20.29 \\
UnifRes-1A & -- & PPL 20.30 \\
Anchor8-g96 & -- & PPL 20.33 \\
Dense-INT4 & -- & PPL 20.30 \\
Dense-INT2 & -- & PPL 21.58 \\

%% file: main.bbl
\begin{thebibliography}{22}
\providecommand{\natexlab}[1]{#1}
\providecommand{\url}[1]{\texttt{#1}}
\expandafter\ifx\csname urlstyle\endcsname\relax
  \providecommand{\doi}[1]{doi: #1}\else
  \providecommand{\doi}{doi: \begingroup \urlstyle{rm}\Url}\fi

\bibitem[Chen et~al.(2026)Chen, Kang, Zhang, Wang, and Jia]{hla2026}
Chen, Y., Kang, F., Zhang, S., Wang, N., and Jia, R.
\newblock Hybrid latent attention for looped language models, 2026.

\bibitem[Cheong \& Yoo(2026)Cheong and Yoo]{loopvq2026}
Cheong, M. and Yoo, S.
\newblock {LoopVQ}: Sub 1-bit {KV} cache quantization for looped transformers,
  2026.

\bibitem[Cobbe et~al.(2021)Cobbe, Kosaraju, Bavarian, et~al.]{gsm8k2021}
Cobbe, K., Kosaraju, V., Bavarian, M., et~al.
\newblock Training verifiers to solve math word problems, 2021.

\bibitem[Gao et~al.(2026)Gao, Yang, Meng, Chen, and Li]{gaugerope2026}
Gao, Y., Yang, X., Meng, L., Chen, Y., and Li, D.
\newblock {GaugeRoPE}: {RoPE}-compatible executable latent attention, 2026.

\bibitem[Geiping et~al.(2025)]{huginn2025}
Geiping, J. et~al.
\newblock Scaling up test-time compute with latent reasoning: A recurrent depth
  approach, 2025.

\bibitem[Khalaf et~al.(2026)Khalaf, Shamshoum, Hodos, Sieradzki, and
  Schuster]{anchorkv2026}
Khalaf, M., Shamshoum, Y., Hodos, N., Sieradzki, Y., and Schuster, A.
\newblock {AnchorKV}: Anchor-residual {KV} cache compression, 2026.

\bibitem[Kim et~al.(2026)]{residualquant2026}
Kim, S. et~al.
\newblock {ResidualQuant}: {KV} cache quantization for looped transformers with
  2-bit residuals, 2026.
\newblock Code: github.com/heejunkim00/ResidualQuant.

\bibitem[Li et~al.(2026)Li, Zhang, Cheng, Li, and Zhang]{loopy2026}
Li, Z., Zhang, Y., Cheng, J., Li, X., and Zhang, W.
\newblock {Loopy}: Low-bit quantization framework for looped language models,
  2026.

\bibitem[Lightman et~al.(2023)Lightman, Kosaraju, Burda, Edwards, Baker, Lee,
  Leike, Schulman, Sutskever, and Cobbe]{math500}
Lightman, H., Kosaraju, V., Burda, Y., Edwards, H., Baker, B., Lee, T., Leike,
  J., Schulman, J., Sutskever, I., and Cobbe, K.
\newblock Let's verify step by step, 2023.
\newblock MATH-500: huggingface.co/datasets/HuggingFaceH4/MATH-500.

\bibitem[Lu et~al.(2026)Lu, Li, Ni, Tang, Kong, Yang, Guo, and Gao]{welm2026}
Lu, D., Li, R., Ni, Z., Tang, Y., Kong, X., Yang, J., Guo, J., and Gao, L.
\newblock Where {KV}-cache error lives in looped language models: A diagnostic
  study of ouro and huginn, 2026.

\bibitem[Merity et~al.(2017)Merity, Xiong, Bradbury, and Socher]{wikitext2}
Merity, S., Xiong, C., Bradbury, J., and Socher, R.
\newblock Pointer sentinel mixture models.
\newblock In \emph{International Conference on Learning Representations
  (ICLR)}, 2017.

\bibitem[O'Neill \& Reid(2026)O'Neill and Reid]{lla2026}
O'Neill, J. and Reid, F.
\newblock Looped latent attention: Cross-loop {KV} compression for looped
  transformers, 2026.

\bibitem[Shah \& Kukkala(2026)Shah and Kukkala]{localaffine2026}
Shah, S. and Kukkala, R.
\newblock Local affine quantization for {KV} caches: From shared ranges to
  prediction error, 2026.

\bibitem[Shao et~al.(2026)Shao, Huang, Chen, Shao, Wang, Yu, Li, Zhang, Cheng,
  and Tsui]{flagrot2026}
Shao, K., Huang, X., Chen, J., Shao, J., Wang, Y., Yu, J., Li, Q., Zhang, W.,
  Cheng, K.-T., and Tsui, C.~Y.
\newblock {FlagRot}: Selective rotation for low-bit {KV} caches, 2026.

\bibitem[Shutova et~al.(2025)]{aquakv2025}
Shutova, A. et~al.
\newblock Cache me if you must: Adaptive key-value quantization for {LLM}s,
  2025.

\bibitem[Wu et~al.(2026)Wu, He, Kang, Jin, Wang, Xu, Lin, Dong, Luo, Wu, Wang,
  Hu, and Chen]{dla2026}
Wu, Z., He, W., Kang, X., Jin, Y., Wang, H., Xu, H., Lin, W., Dong, Y., Luo,
  Y., Wu, X., Wang, Y., Hu, J., and Chen, H.
\newblock {DLA}: Decomposed latent attention for looped language models, 2026.

\bibitem[Yang \& Liu(2026)Yang and Liu]{flashloop2026}
Yang, W. and Liu, S.
\newblock {FlashLoop}: Fast and memory-efficient looped transformers via lazy
  updates, 2026.

\bibitem[Zhao et~al.(2026)Zhao, Xu, Hu, Liu, Sun, and Yang]{loopquant2026}
Zhao, Z., Xu, Z., Hu, X., Liu, L., Sun, G., and Yang, D.
\newblock {LoopQuant}: Accurate and efficient post-training quantization for
  looped transformers, 2026.

\bibitem[Zheng et~al.(2026)Zheng, Zhu, Chai, Chen, He, Xu, Hu, Zhang, Wu,
  Zhang, Li, and Cheng]{tala2026}
Zheng, D., Zhu, T., Chai, Y., Chen, X., He, Z., Xu, Z., Hu, X., Zhang, X., Wu,
  Z., Zhang, Z., Li, Y., and Cheng, Y.
\newblock Breaking the {KV} cache bottleneck in looped transformers with shared
  token latents, 2026.

\bibitem[Zhou et~al.(2026{\natexlab{a}})Zhou, Zhang, Wu, Wang, Nixon, and
  Yang]{loopkv2026}
Zhou, T., Zhang, Y., Wu, T., Wang, Z., Nixon, W., and Yang, J.
\newblock {LoopKV}: Loop-aware {KV} cache compression for serving looped
  transformers, 2026{\natexlab{a}}.

\bibitem[Zhou et~al.(2026{\natexlab{b}})Zhou, Wu, Jiang, Ren, Han, Zhao, Cai,
  and Li]{multialloc2026}
Zhou, Y., Wu, Z., Jiang, R., Ren, D., Han, Y., Zhao, W., Cai, D., and Li, W.
\newblock {MultiAlloc}: Budget-aware precision allocation for {KV} cache
  quantization, 2026{\natexlab{b}}.

\bibitem[Zhu et~al.(2025)]{ouro2025}
Zhu, R.-J. et~al.
\newblock Scaling latent reasoning via looped language models, 2025.

\end{thebibliography}
